\pdfoutput=1
\documentclass[letterpaper,journal]{IEEEtran}
\ifdefined\pdfminorversion\pdfminorversion=7\relax\fi
\usepackage{amsmath,amssymb}
\usepackage{graphicx,booktabs,array,tabularx,multirow}
\usepackage{algorithm,algorithmic}
\usepackage{cite,textcomp,url,xcolor}
\usepackage{placeins}
\usepackage[colorlinks,linkcolor=blue,anchorcolor=black,citecolor=blue]{hyperref}

\DeclareMathOperator{\clip}{clip}
\DeclareMathOperator{\Norm}{Norm}

\newcounter{algline}\newcommand{\algline}[2][0em]{%
  \refstepcounter{algline}%
  \noindent\makebox[1.4em][r]{\footnotesize\thealgline:\ }%
  \hspace*{#1}\parbox[t]{\dimexpr\linewidth-1.5em-#1\relax}{\raggedright #2}\par\vspace{2pt}%
}
\newcommand{\algphase}[1]{%
  \vspace{2pt}\noindent\textcolor{black!65}{\textit{\small $\triangleright$ #1}}\par\vspace{2pt}%
}

\title{Residual Reinforcement Learning for Policy Optimization in Dual-Arm Cooperative Manipulation}

\author{Yongle Zhong, Bin Zhang$^\dagger$, Shunshun Bao, Weiwei Shang\\
$^\dagger$Corresponding Author\\
University of Science and Technology of China%
\thanks{This work has been submitted to the IEEE for possible publication. Copyright may be transferred without notice, after which this version may no longer be accessible.}%
}

\begin{document}
\maketitle
\raggedbottom
\begin{abstract}
In dual-arm cooperative manipulation, offline imitation policies suffer from limited demonstration coverage and open-loop action chunking, causing local errors to couple and amplify across both arms under closed-chain constraints and inducing relative-pose misalignment and coordination degradation. To address this, a novel residual reinforcement learning framework is proposed in this article, where a pretrained diffusion base policy is frozen to preserve coordination priors while per-step closed-loop corrections are learned via residual Twin Delayed Deep Deterministic Policy Gradient (TD3). First, because uniform residual penalties either disrupt cooperation or impede adjustment, a Predictor of Base-policy Completion (PBC) is constructed to estimate completion probability from observations and adaptively modulate residual L2 regularization, preserving priors in reliable states while relaxing constraints for recovery. Second, because critical contact and constraint-violation transitions are scarce in long-horizon trajectories, a prioritized experience replay (PER) scheme, Soft-Stage PER, is designed to modulate temporal-difference error with task-stage indicators and normalized closed-chain constraint diagnostics, prioritizing cooperative-correction samples and improving fine-tuning efficiency. Simulation and real-robot experiments demonstrate that, using multiview images, proprioception, and sparse binary rewards, the proposed framework substantially improves success rates, training stability, coordination consistency, and multistage execution efficiency. Project page and supplementary materials are available at \url{https://le1a1le.github.io/bimanual-residual-rl/}.
\end{abstract}

\def\abstractname{Note to Practitioners}
\begin{abstract}
This article addresses the practical deployment of dual-arm manipulation
policies in industrial assembly and automated laboratory settings, where
purely offline imitation policies often drift, misalign, or jam under
tight clearances, contact disturbances, and closed-chain inter-arm
coupling. In these scenarios, retraining end-to-end policies from scratch
or engineering dense contact rewards is costly and impractical on
physical platforms due to safety constraints and reset overhead. To
overcome these limitations, the proposed framework allows engineers to
freeze an existing pretrained diffusion base policy and attach a
lightweight residual TD3 controller for online fine-tuning. The
high-level policy operates solely on multiview camera images, robot
proprioception, and sparse binary success signals, working alongside a
low-level admittance controller to achieve compliant contact execution.
Because all auxiliary training components---namely the PBC, Soft-Stage
PER, task-stage indicators, and quadratic-programming closed-chain
constraint diagnostics---are active only during training and disabled at
deployment, forward inference overhead remains identical to ordinary
residual control at the 15 Hz high-level policy loop while coordinating
smoothly with the 125 Hz low-level servo and admittance controller on the
dual-arm hardware. In practice, an initial set of independent
base-policy rollouts with binary episode outcomes is needed to pretrain
the PBC prior to online fine-tuning, and safety boundaries such as
residual action clipping, workspace limits, and joint velocity/torque
bounds should be enforced during physical exploration. In future work,
integrating force or tactile sensing into the high-level policy
observation space alongside incremental online calibration of the PBC and
adaptive residual bounds can further handle larger initial positioning
errors, tight blind contact, and broader dual-arm manipulation scenarios.
\end{abstract}

\section{Introduction}\label{sec:introduction}

\IEEEPARstart{D}{ual-arm} robot manipulation is widely used in
industrial manufacturing, precision assembly, and automated laboratory
environments. Compared with a single arm, a dual-arm robot provides a
larger workspace and greater payload capacity, and can coordinate
support and manipulation roles alongside relative-pose regulation to
transport, hand over, align, and assemble workpieces without fixed
fixtures \cite{r1}. However, dual-arm cooperative manipulation places
stringent demands on motion coordination and interaction control. When
both arms act simultaneously on a single object or on two mutually
interacting workpieces, the system forms a closed kinematic chain that
couples end-effector pose errors, interaction forces, and motion
trajectories; a local deviation on either arm can propagate through the
closed chain, inducing relative-pose misalignment, excessive internal
forces, or contact jamming \cite{r2}. Consequently, dual-arm cooperative
manipulation requires generating long-horizon trajectories that satisfy
collision avoidance, reachability, and inter-arm coordination
constraints while maintaining timely, stable, and recoverable
closed-loop adjustments during relative-pose regulation, stage
transitions, and coupled closed-chain interactions.

Traditional dual-arm manipulation methods address these requirements
through coordinated planning and compliance control. At the planning
level, arm roles are assigned based on workpiece reachability, operation
sequence, and intermediate-state stability, while action sequences are
organized using environmental constraints and causal task relationships;
relative-pose and closed-chain kinematic constraints are combined with
collision avoidance to plan coordinated trajectories. At the control
level, hybrid force/position, impedance, and admittance control regulate
end-effector interaction forces and motion responses \cite{r3,r4}. To
handle changing contact conditions, adaptive and learning-based variable
impedance control further introduces online parameter regulation to
improve environmental adaptability \cite{r5}. Nevertheless, adaptive
compliance regulation alone does not resolve task-level dual-arm motion
coordination or multistage transitions. Methods relying on predefined
task flows often require retuning planning constraints, stage-switching
conditions, and control strategies whenever object poses, grasp
relationships, or interaction dynamics change. Effectively integrating
dual-arm motion coordination, contact compliance control, and
multistage decision-making therefore remains an active challenge in
complex dual-arm manipulation.

To reduce the dependence on predefined workflows and hand-crafted
controllers, recent studies have adopted imitation learning to acquire
dual-arm policies directly from expert demonstrations. Behavior cloning
learns observation-to-action mappings directly; Action Chunking with
Transformers (ACT)~\cite{r6} shortens the effective decision horizon of
long-horizon tasks via action chunking, while Diffusion Policy \cite{r7}
formulates action generation as a conditional denoising process to
represent multimodal action distributions and produce smooth action
sequences. Building on these foundations, recent approaches incorporate
force feedback and time-varying stiffness into imitation policies or
combine constraint-manifold-guided diffusion planning with local
compliant refinement to enhance interaction adaptability \cite{r8,r9}.
Despite these advances, offline imitation remains constrained by
demonstration quality and state coverage. Failure modes involving
relative-pose drift, tilt, contact jamming, and unbalanced closed-chain
internal forces are seldom covered adequately by finite demonstrations.
Moreover, once perception errors or interaction disturbances push the
system outside the demonstration distribution, local errors compound
over time. Although action chunking promotes trajectory smoothness,
executing queued action blocks introduces open-loop behavior or
low-frequency replanning that limits responsiveness to fast-changing
interaction states. Pretrained imitation policies thus furnish strong
global coordination priors, yet offline imitation alone cannot ensure
reliable closed-loop error recovery during tightly coupled dual-arm
stages.

Reinforcement learning (RL) enables policies initialized from
demonstrations to acquire corrective and recovery behaviors through
direct environmental interaction and task rewards. Residual RL further
preserves the principal actions generated by a base policy and learns
local corrections, offering an efficient paradigm for leveraging
existing manipulation priors during online optimization \cite{r10}.
Recent advances improve imitation policies via per-step closed-loop
correction with progressive bounded residual exploration (Policy
Decorator~\cite{r11}), off-policy residual fine-tuning on physical
dual-arm platforms (ResFiT \cite{r12}), and base-policy value estimation
with candidate-action gating (Q2RL \cite{r13}). While these works
demonstrate the value of retaining pretrained priors, dual-arm
cooperative manipulation requires explicitly accounting for how residual
intervention interacts with the coupled dual-arm state. First,
cooperative execution depends on the relative pose and interaction state
jointly formed by both arms: local residual actions can compensate for
pose bias and contact disturbances, yet unwarranted perturbations can
disrupt stable support and coordination. Residual constraints should
therefore adapt continuously to the reliability of the base policy
across task states. Second, critical cooperative phases---such as
relative-pose refinement, stage transitions, and disturbance
recovery---occupy only a small fraction of long-horizon trajectories.
Organizing replay solely by data source or temporal-difference (TD)
error fails to capture task progression and closed-chain constraint
states, motivating stage- and constraint-aware experience prioritization
under limited online interaction budgets.

To overcome these challenges, this article proposes a residual RL
framework for dual-arm cooperative manipulation. The framework freezes a
base policy (instantiated with a pretrained Diffusion Policy) to
preserve long-horizon coordination priors and introduces residual Twin
Delayed Deep Deterministic Policy Gradient (TD3) for small-magnitude,
per-step closed-loop correction. Online fine-tuning is further enhanced
along two complementary axes: adaptive residual constraint modulation
and stage- and constraint-aware experience prioritization.

First, to balance prior preservation against local error recovery, we
introduce the Predictor of Base-policy Completion (PBC). We execute the
frozen base policy independently and supervise the PBC with episode-level
success and failure outcomes to estimate the completion likelihood of
the base policy from current observations. During online fine-tuning,
this predicted likelihood continuously modulates the residual L2 penalty
coefficient: higher predicted reliability tightens deviation penalties to
protect established dual-arm coordination, whereas lower reliability
relaxes the constraint to provide local exploration space for pose
adjustment and recovery. Notably, the PBC governs only the regularization
strength, leaving the correction direction entirely to the action-value
gradient of the TD3 critic.

Second, to mitigate the scarcity of critical interaction transitions in
long-horizon trajectories, we design a new prioritized experience replay
(PER) scheme, termed Soft-Stage PER. Under uniform replay, brief yet decisive cooperative phases---such
as stage transitions, relative-pose refinement, and recovery from
constraint violations---are diluted by abundant free-space motion
samples, whereas standard TD-error prioritization does not explicitly
encode task stages or geometric coordination errors. By modulating TD
error with dual-arm task-stage gating and normalized
quadratic-programming (QP) closed-chain constraint diagnostics in the
composite sampling priority, Soft-Stage PER directs finite online updates toward the most informative
cooperative-correction transitions.

The main contributions of this article are summarized as follows:

\begin{itemize}
\item[1)]
  We propose a PBC-guided residual regularization mechanism for
  dual-arm robot cooperative manipulation. Addressing the dual demands
  of preserving stable inter-arm cooperation and correcting local
  relative-pose and contact errors, it adaptively adjusts the penalty on
  deviations from base-policy actions according to observation-dependent
  base-policy reliability, thereby balancing the retention of existing
  dual-arm manipulation priors with the learning of local corrective
  capabilities.
\item[2)]
  We propose a novel Soft-Stage PER scheme for dual-arm robot online
  fine-tuning that modulates TD-error magnitude with dual-arm task-stage
  gating and normalized QP-based closed-chain constraint diagnostics. Addressing the scarcity of
  dual-arm alignment, contact-transition, and cooperative-recovery
  experiences in long-horizon trajectories, it elevates the sampling
  priority of these critical transitions and improves sample utilization
  efficiency during online residual fine-tuning.
\item[3)]
  We establish a systematic evaluation suite spanning four simulated
  dual-arm benchmarks and two physical dual-arm tasks---encompassing
  baseline comparisons, progressive ablations, mechanism analyses, and
  disturbance robustness tests---demonstrating reliable gains in task
  success rate, training stability, dual-arm coordination consistency,
  and execution efficiency.
\end{itemize}

The remainder of this article is organized as follows. Section~\ref{sec:related-work} reviews related work on dual-arm coordinated
planning, compliance control, imitation learning, and reinforcement
learning. Section \ref{sec:method} formulates the dual-arm manipulation
problem and details the overall framework, diffusion base-policy
pretraining, PBC residual regularization, and Soft-Stage PER. Section
\ref{sec:experiments} presents the simulation and real-robot
evaluations, ablation studies, mechanism analyses, and discussion.
Section~\ref{sec:conclusion} concludes the article.

\section{Related Work}\label{sec:related-work}

\subsection{Coordinated Dual-Arm Planning and Compliance
Control}\label{coordinated-bimanual-planning-and-compliant-control}

Classical dual-arm cooperative manipulation typically addresses dual-arm
coordination separately at the planning and control layers. In the
planning layer, arm roles are determined from object reachability,
operation order, and intermediate-state stability, while trajectories
are generated subject to collision avoidance, task paths, and
closed-chain kinematic constraints. Wang et al.~\cite{r14} organized
dual-arm assembly sequences by combining environmental constraints with
causal task relationships, and Wang et al.~\cite{r15} developed a
parallel constrained differential dynamic programming (DDP) planner that
jointly optimizes dual-arm trajectories and coupling constraints to
improve computational efficiency. Such methods explicitly encode role
allocation, dual-arm object holding, and relative motion, yielding
interpretable geometric consistency across trajectories.

In the control layer, nominal planned trajectories are paired with
compliance control to accommodate localization and contact errors.
Impedance control shapes dynamic contact responses between end-effector
motion and interaction forces: Lee et al.~\cite{r16} adopted a relative
Jacobian formulation to describe the relative motion between dual end
effectors, simplifying the task-space trajectory and impedance
specification. For contact-rich operations, Suomalainen et al.~\cite{r3}
improved error accommodation via master--slave compliance
configurations, and Jiao et al.~\cite{r4} integrated macroscopic motion
planning with fine compliance regulation to enhance adaptability under
contact uncertainty. To handle varying interaction conditions, adaptive
and learning-based variable impedance control has been actively
explored. Li et al.~\cite{r17} coupled deep-RL parameter tuning with
variable impedance feedback and analyzed stability and convergence
during sustained contact with unknown surfaces. For dual-arm cooperative
manipulation, Karim et al.~\cite{r18} proposed DA-VIL, combining
RL-based stiffness prediction with an optimization controller to adapt
to objects of varying masses and geometries during transport.

While these methods offer clear physical interpretability and direct
integration with kinematic and contact models, their applicability
remains coupled to specific control architectures, feedback modalities,
and modeling assumptions. In complex dual-arm interactions, grasp
offsets, friction variations, and unmodeled compliance readily push
actual contact states away from nominal expectations, and multistage
tasks further require synchronizing compliance tuning with reference
motion and stage transitions. Thus, reducing dependence on manually
engineered workflows while acquiring closed-loop cooperative recovery
from abnormal contact remains a central challenge.

\begin{figure*}[!t]
	\centering
	\includegraphics[width=0.8\linewidth]{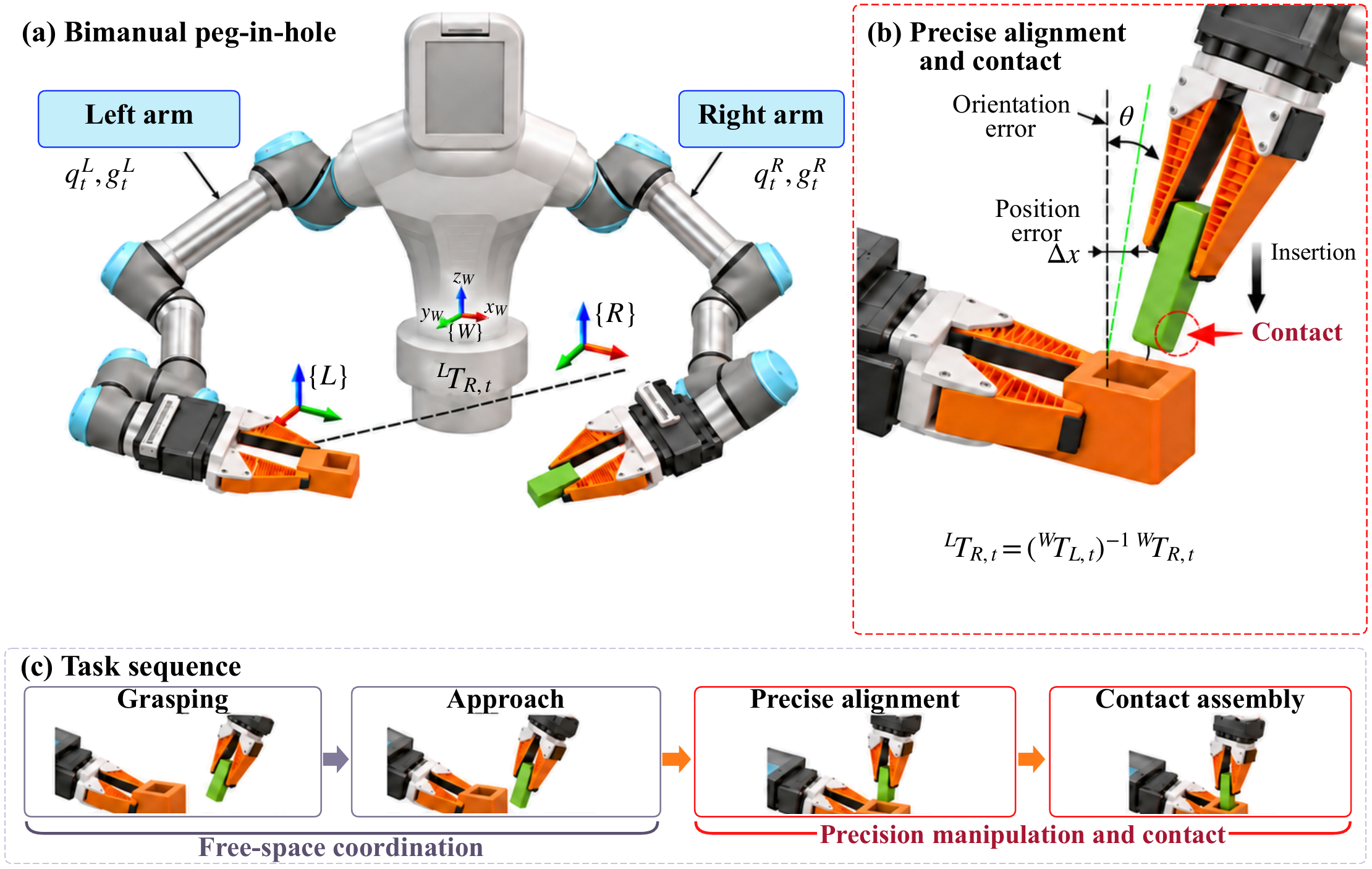}
	\caption{Relative-pose formulation and task stages in dual-arm cooperative manipulation. (a) Dual-arm coordinate frames and state
		definitions; (b) relative-pose misalignment and contact interaction
		during precise alignment; (c) task progression from free-space
		coordination to fine contact manipulation.}\label{fig:geometry}
\end{figure*}
\subsection{Imitation Learning Policies for Dual-Arm
Manipulation}\label{imitation-learning-policies-for-bimanual-manipulation}

Imitation learning maps observations directly to joint dual-arm actions
from expert demonstrations, significantly reducing explicit modeling and
task-programming effort. To capture high-dimensional actions, long
temporal dependencies, and multimodal coordination, Zhao et
al.~\cite{r6} introduced ACT, employing action chunking to shorten the
effective horizon of long-horizon dual-arm tasks. Chi et al.~\cite{r7}
proposed Diffusion Policy, modeling multimodal action distributions
through conditional denoising with receding-horizon execution. Liu~et~al.~\cite{r19} further introduced RDT-1B, combining a diffusion
Transformer with unified action representations to strengthen cross-task
dual-arm transfer. Systematic benchmarking by Drolet et al.~\cite{r20}
on high-precision, multi-contact dual-arm tasks demonstrated that policy
architecture strongly influences data efficiency, disturbance
robustness, and training stability. Beyond pure motion imitation, Kamijo
et al.~\cite{r8} proposed Comp-ACT to jointly learn motion trajectories
and variable compliance parameters from demonstrations, although
performance still depends on demonstrations covering the relevant
contact modes and corrective behaviors.

The core limitation of purely offline imitation is that its training
distribution is bounded by demonstration coverage. Abnormal states such
as tilt, jamming, unintended contact, and closed-chain internal-force
imbalance are rarely represented in successful demonstrations; once
either arm drifts outside the demonstration support, its error
propagates through the workpiece or closed-chain coupling to the other
arm. Although action chunking and generative modeling enhance temporal
consistency and multimodality, open-loop execution within each chunk
restricts responsiveness to rapid contact variations. Imitation learning
is therefore well suited for providing nominal long-horizon motion
priors, while interaction-driven online correction is needed to recover
from out-of-distribution contact states.

\subsection{Reinforcement Learning for Dual-Arm
Manipulation}\label{reinforcement-learning-for-bimanual-manipulation}
Reinforcement learning directly optimizes task returns through
environmental interactions without requiring explicit contact models. To
manage high-dimensional dual-arm control, hierarchical structures such
as leader--follower architectures have been explored \cite{r21}, yet
training from scratch under sparse rewards and long horizons suffers
from low sample efficiency and risks dual-arm collisions or excessive
internal forces. To reduce exploration costs, RLPD \cite{r22} combines
offline demonstrations with online interaction data at a high
update-to-data ratio, while DPPO \cite{r23} directly applies
policy-gradient fine-tuning to the denoising process of diffusion
policies.

Residual reinforcement learning freezes a pretrained policy and learns
local corrections within a neighborhood of base actions \cite{r10}.
Recent approaches refine imitation priors through progressive residual
exploration (Policy Decorator \cite{r11}), per-time-step off-policy
residual fine-tuning on physical dual-arm platforms (ResFiT \cite{r12}),
and value-based candidate action gating (Q2RL \cite{r13}). However,
fixed residual bounds, training-step schedules, or discrete gating do
not continuously modulate constraint strength according to
state-dependent base-policy reliability: loose constraints perturb
well-demonstrated free-space motion, whereas overly rigid constraints
restrict joint correction during alignment and contact.

On physical robots, online RL is further governed by interaction
budgets, hardware safety, and reset overhead. Frameworks such as SERL
\cite{r24} and HIL-SERL \cite{r25} significantly improve real-world
sample efficiency through demonstration reuse and human interventions,
although human-in-the-loop guidance requires continuous operator
supervision. Moreover, precision alignment, contact-transition, and
closed-chain constraint-violation transitions occupy only a small share
of long-horizon dual-arm trajectories, where uniform replay dilutes
critical samples and pure TD-error prioritization overlooks the task
stage and coordination consistency. Accordingly, this article combines
base-policy success-probability-guided residual regularization with
stage- and constraint-aware prioritized experience replay to improve
cooperative correction efficiency under sparse rewards and finite
interaction budgets.

\section{Method}\label{sec:method}
\begin{figure*}[!tp]
	\centering
	\includegraphics[width=0.92\linewidth]{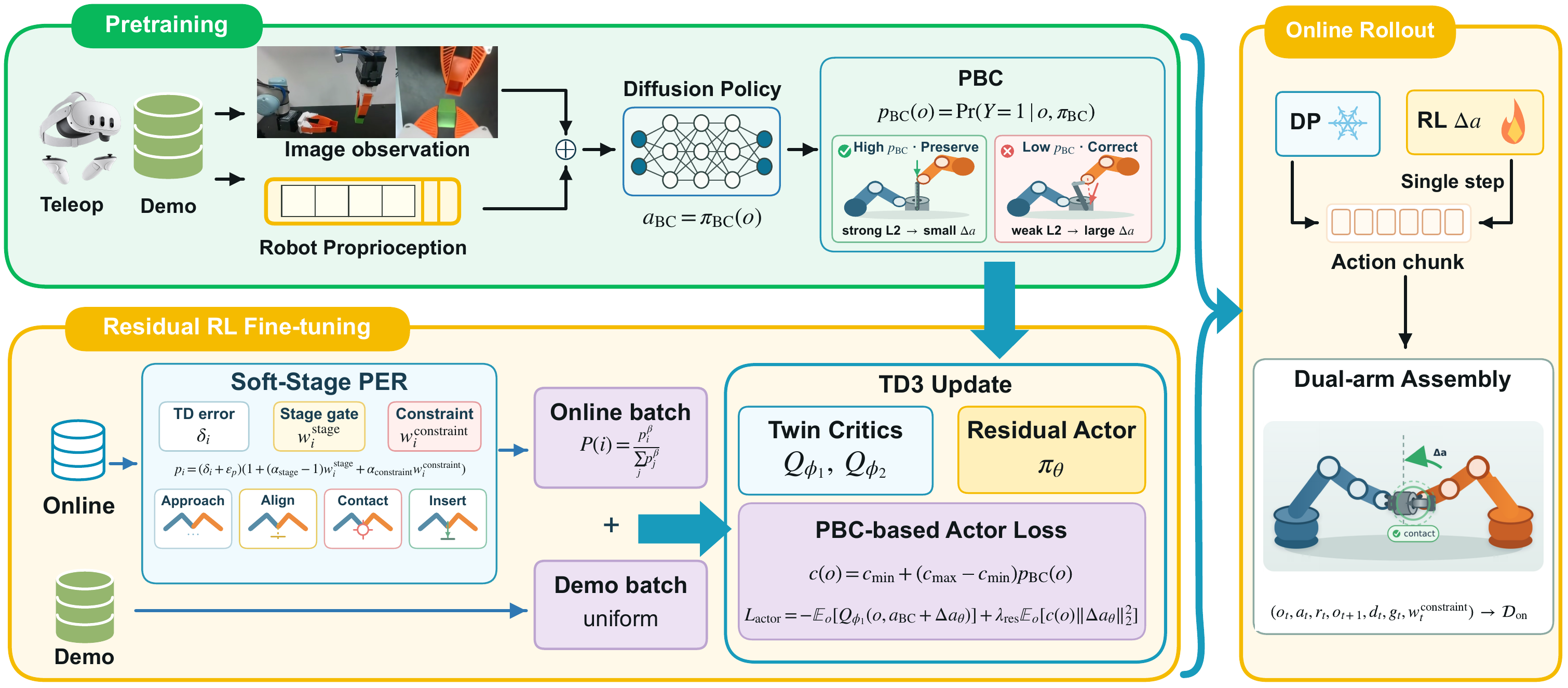}
	\caption{Overall framework integrating offline base-policy and PBC
		pretraining, online residual RL fine-tuning with Soft-Stage PER, and
		closed-loop execution.}\label{fig:framework}
\end{figure*}

\subsection{Problem Formulation for Dual-Arm Cooperative
Manipulation}\label{problem-formulation-for-bimanual-cooperative-manipulation}

As illustrated in Fig. \ref{fig:geometry}, this article considers
long-horizon dual-arm cooperative manipulation spanning sequential
phases from free-space motion (grasping, approach, and coordinated
transport) to tightly coupled interactions (relative-pose regulation,
stage transitions, and compliant contact). When both arms manipulate a
shared object or two mutually interacting workpieces, they form a closed
kinematic chain in which a pose error on either arm propagates into
relative-pose misalignment, internal forces, or contact jamming.
Consequently, the two arms cannot be optimized independently; the
control problem requires preserving long-horizon dual-arm coordination
while applying per-step closed-loop corrections during coupled
interaction phases.

We formulate this task as a partially observable Markov decision process (POMDP):
\begin{equation}
\mathcal{M}=(\mathcal{S},\mathcal{O},\mathcal{A},P,R,\gamma),
\label{eq:pomdp}
\end{equation}
where \(\mathcal{S}\), \(\mathcal{O}\), and \(\mathcal{A}\) denote the
environment state space, observation space, and joint dual-arm action
space, respectively; at discrete time step \(t\), \(s_t\in\mathcal{S}\),
\(o_t\in\mathcal{O}\), and \(a_t\in\mathcal{A}\) denote the environment
state, robot observation, and joint dual-arm action, respectively;
\(P(s_{t+1}\mid s_t,a_t)\) is the state transition kernel,
\(R(s_t,a_t)\) is the reward function, and \(\gamma\in[0,1)\) is the
discount factor. Latent contact states and exact workpiece poses remain
unobservable in \(s_t\in\mathcal{S}\), whereas the high-level policy
receives the observation \(o_t\in\mathcal{O}\) comprising multiview
images and robot proprioception:
\begin{equation}
o_t=\{I_t,q_t\},
\label{eq:observation}
\end{equation}
where \(I_t\) denotes the multiview camera images at step \(t\) and
\(q_t\) denotes robot proprioception, structured as
\begin{equation}
q_t=\bigl[q_t^L,q_t^R,{}^WT_{L,t},{}^WT_{R,t},g_t^L,g_t^R\bigr],
\label{eq:proprioception}
\end{equation}
where \(q_t^L\) and \(q_t^R\) are the left- and right-arm joint states,
respectively; \({}^WT_{L,t},{}^WT_{R,t}\in\mathrm{SE}(3)\) are the
respective end-effector poses in the world frame (encoded in vector form
within \(q_t\)), and \(g_t^L\) and \(g_t^R\) are the gripper states.
From the two end-effector poses, the relative transformation is given
by
\begin{equation}
{}^LT_{R,t}=({}^WT_{L,t})^{-1}\,{}^WT_{R,t}\in\mathrm{SE}(3),
\label{eq:relative-pose}
\end{equation}
which maps coordinates from the right end-effector frame to the left
end-effector frame and directly characterizes inter-arm geometric
coordination and closed-chain consistency.

In the action space, left- and right-arm commands are concatenated into
a joint action \(a_t=[(a_t^L)^\top,(a_t^R)^\top]^\top\) to capture
inter-arm coupling. Given a frozen base policy \(\pi_{\mathrm{BC}}\)
providing nominal long-horizon motions and a trainable residual policy
\(\pi_\theta\) parameterized by \(\theta\), the executed reference action
at step \(t\) is
\begin{equation}
a_t=\clip\bigl(a_t^{\mathrm{BC}}+\Delta a_t,a_{\min},a_{\max}\bigr),
\label{eq:executed-action}
\end{equation}
where \(a_t^{\mathrm{BC}}\) is the nominal dual-arm action from
\(\pi_{\mathrm{BC}}\), \(\Delta a_t\) is the per-step residual
correction generated by \(\pi_\theta\), and
\(\clip(\cdot,a_{\min},a_{\max})\) bounds each component to
\([a_{\min},a_{\max}]=[-\mathbf{1},\mathbf{1}]\) in the normalized
action space. On physical hardware, \(a_t\) serves as the reference
motion for a low-level admittance controller that modulates tracking via
interaction-force feedback for compliant contact execution, and is
subsumed into the closed-loop environment dynamics \(P\).

We adopt a sparse binary reward \(r_t=R(s_t,a_t)\in\{0,1\}\), which
equals \(1\) solely upon task completion and \(0\) otherwise. Episodes
terminate upon task success, safety-limit violation, or reaching the
horizon limit. Letting \(\pi_\theta^{\mathrm{comb}}\) denote the clipped
composite policy in (\ref{eq:executed-action}), the optimization
objective maximizes the expected discounted return:
\begin{equation}
J(\theta)=\mathbb{E}_{\tau\sim\pi_\theta^{\mathrm{comb}}}\!\left[\sum_{t=0}^{T}\gamma^t r_t\right],
\label{eq:return}
\end{equation}
where \(\tau\) is a trajectory rolled out under
\(\pi_\theta^{\mathrm{comb}}\) and the low-level control stack, \(T\) is
the episode termination step, and \(\gamma^t\) denotes the \(t\)-th
power of the discount factor \(\gamma\) applied to the step-\(t\) reward
\(r_t\).

\subsection{Overall Framework}\label{overall-framework}

As depicted in Fig. \ref{fig:framework}, the proposed framework
comprises offline pretraining and online residual RL fine-tuning,
followed by lightweight closed-loop deployment. During offline
pretraining, a base policy \(\pi_{\mathrm{BC}}\) (instantiated as a
Diffusion Policy) is trained on multiview images and robot
proprioception from teleoperated demonstrations and then frozen.
Independent rollouts of \(\pi_{\mathrm{BC}}\) subsequently produce
episode-level success and failure outcomes to train the PBC, which is
likewise frozen prior to online RL. During online residual fine-tuning,
both \(\pi_{\mathrm{BC}}\) and the PBC remain fixed while a residual
TD3 agent learns bounded per-step corrections using balanced
mini-batches drawn equally from uniformly sampled demonstrations and
prioritized online interactions. Specifically, the PBC adaptively scales
the residual L2 penalty in the actor loss according to
observation-dependent base-policy reliability, whereas Soft-Stage PER
modulates TD error with task-stage indicators and normalized closed-chain
constraint diagnostics to prioritize online transitions.

During online rollout and deployment, the frozen base policy and
residual actor operate at complementary temporal scales: at each
replanning step \(t_0\), \(\pi_{\mathrm{BC}}\) maps \(o_{t_0}\) to an
action chunk \(A_{t_0}^{\mathrm{BC}}\), from which the active nominal
action \(a_t^{\mathrm{BC}}\) is retrieved at control step \(t\ge t_0\)
and fed together with the latest observation \(o_t\) into the residual
actor:
\begin{equation}
o_{t_0}\xrightarrow{\pi_{\mathrm{BC}}}A_{t_0}^{\mathrm{BC}}\longrightarrow a_t^{\mathrm{BC}},\qquad (o_t,a_t^{\mathrm{BC}})\xrightarrow{\pi_\theta}\Delta a_t.
\label{eq:framework}
\end{equation}

The clipped composite action in (\ref{eq:executed-action}) is then
executed via the low-level admittance controller. Crucially, all
auxiliary training components---PBC, Soft-Stage PER, task-stage labels,
and constraint diagnostics---neither enter the policy observation space,
alter the sparse environment rewards, nor backpropagate through the
frozen base policy.

\subsection{Dual-Arm Diffusion Policy
Pretraining}\label{bimanual-diffusion-policy-pretraining}

Teleoperation yields \(N\) dual-arm demonstration trajectories:
\begin{equation}
\mathcal{D}_{\mathrm{demo}}=\{\tau_i\}_{i=1}^{N},\qquad \tau_i=\{(o_t,a_t,o_{t+1},r_t,d_t)\}_{t=0}^{T_i},
\label{eq:demonstrations}
\end{equation}
where \(d_t\) is the episode termination flag. Demonstrated joint
actions contain control commands for both manipulators, enabling direct
modeling of dual-arm coordination timing across grasping, approach,
transport, and fine interaction. Rather than predicting single steps in
isolation, Diffusion Policy predicts an action chunk of length \(H\) at
step \(t\):
\begin{equation}
A_t^{\mathrm{BC}}=\bigl[a_{t|t}^{\mathrm{BC}},a_{t+1|t}^{\mathrm{BC}},\ldots,a_{t+H-1|t}^{\mathrm{BC}}\bigr].
\label{eq:action-chunk}
\end{equation}

Action-chunk modeling captures temporal coordination across steps and
provides a smooth long-horizon prior. During training,
observation--chunk pairs \((o,A)\) are sampled from
\(\mathcal{D}_{\mathrm{demo}}\), Gaussian noise scaled to diffusion step
\(k\) is added to form a noisy chunk \(A^k\), and a conditional
denoising network \(\epsilon_\varphi\) is trained via
\begin{equation}
\mathcal{L}_{\mathrm{DP}}(\varphi)=\mathbb{E}_{(o,A),k,\epsilon}\!\left[\|\epsilon-\epsilon_\varphi(A^k,o,k)\|_2^2\right],
\label{eq:diffusion-loss}
\end{equation}
where \(\epsilon\sim\mathcal{N}(0,I)\) matches the chunk dimensionality.
Once trained, the base-policy parameters \(\varphi\) are frozen for all
subsequent residual fine-tuning.

During online execution, the base policy replans action chunks at a
fixed frequency and writes them to an action queue. At control cycle
\(t\), the active single-step base action is retrieved via
\begin{equation}
a_t^{\mathrm{BC}}=A_{t_0}^{\mathrm{BC}}[t-t_0],
\label{eq:queue}
\end{equation}
where \(t_0\) is the most recent replanning step. The base policy thus
maintains long-horizon trajectory smoothness, while the residual actor
reads the latest observation at every control step for high-frequency
closed-loop correction of alignment errors, contact disturbances, and
relative-pose drift.

\subsection{Dual-Arm Residual Reinforcement Learning
Fine-Tuning}\label{bimanual-residual-reinforcement-learning-fine-tuning}

\subsubsection{Dual-Arm Residual Policy Based on Residual
TD3}\label{bimanual-residual-policy-based-on-residual-td3}

Because the base policy already captures nominal long-horizon dual-arm
behaviors, online fine-tuning freezes \(\pi_{\mathrm{BC}}\) and applies
TD3 \cite{r26} to learn bounded local corrections within a compact
neighborhood of demonstrated motions. At each control step, the residual
actor takes both the latest observation and the active base action:
\begin{equation}
\widetilde{a}_t^{\mathrm{res}}=\pi_\theta(o_t,a_t^{\mathrm{BC}}),\qquad \Delta a_t=\kappa\odot\tanh(\widetilde{a}_t^{\mathrm{res}}),
\label{eq:residual}
\end{equation}
where \(\kappa\) is the per-dimension residual scale bounding correction
magnitude across both arms.

Twin critics evaluate the complete executed action in
(\ref{eq:executed-action}) rather than isolated base or residual
components. Given a transition \((o_t,a_t,r_t,o_{t+1},d_t)\) with
termination indicator \(d_t\in\{0,1\}\), two critic networks
\(Q_{\phi_1}\) and \(Q_{\phi_2}\) (with target copies
\(Q_{\bar\phi_1},Q_{\bar\phi_2}\) and target actor \(\pi_{\bar\theta}\))
compute the smoothed target action and bootstrapped TD target:
\begin{equation}
\begin{aligned}
\Delta\widetilde{a}_{t+1}&=\kappa\odot\tanh\!\left(\pi_{\bar\theta}(o_{t+1},a_{t+1}^{\mathrm{BC}})\right)+\xi_{t+1},\\
\widetilde{a}_{t+1}&=\clip\bigl(a_{t+1}^{\mathrm{BC}}+\Delta\widetilde{a}_{t+1},a_{\min},a_{\max}\bigr),
\end{aligned}
\label{eq:target-action}
\end{equation}
\begin{equation}
y_t^{\mathrm{TD}}=r_t+\gamma(1-d_t)\min_{k\in\{1,2\}}Q_{\bar\phi_k}(o_{t+1},\widetilde{a}_{t+1}),
\label{eq:td-target}
\end{equation}
where \(\xi_{t+1}\) denotes clipped zero-mean Gaussian smoothing noise.
Taking the minimum of the twin target critics mitigates value
overestimation, whereas delayed actor updates and Polyak target
averaging stabilize online optimization.

\subsubsection{PBC and Adaptive Residual
Regularization}\label{success-predictor-pbc-and-adaptive-residual-regularization}

While \(\kappa\) bounds the maximum residual magnitude, the reliability
of \(\pi_{\mathrm{BC}}\) varies markedly across task phases: the
free-space approach and well-covered transport are highly reliable,
whereas fine relative-pose regulation and coupled contact interaction
are sensitive to minor pose errors and inter-arm asynchrony. Applying a
uniform residual penalty risks either perturbing reliable nominal motion
or overly suppressing necessary local recovery. We therefore introduce
the PBC:
\begin{equation}
p_{\mathrm{BC}}(o_t)\approx\Pr(Y=1\mid o_t,\pi_{\mathrm{BC}}),
\label{eq:success-probability}
\end{equation}
where \(Y\in\{0,1\}\) denotes eventual episode success when continuing
solely under the frozen base policy from \(o_t\).

To keep this probability semantics invariant, supervision is collected
strictly from independent rollouts of the frozen base policy, where
every observation \(o_i\) along a rollout inherits the terminal binary
outcome \(y_i\in\{0,1\}\) of that episode without requiring dense
rewards. Parameterized by \(\psi\) with a dedicated visual encoder
\(f_\psi\) and prediction head \(h_\psi\) decoupled from the TD3
networks, the PBC predicts
\(p_{\mathrm{BC}}(o_t)=\sigma\bigl(h_\psi(f_\psi(I_t),q_t)\bigr)\) via
the sigmoid function \(\sigma(\cdot)\) and minimizes the binary
cross-entropy loss over mini-batches \(\mathcal{B}_{\mathrm{PBC}}\):
\begin{equation}
\begin{aligned}
\mathcal{L}_{\mathrm{PBC}}(\psi)={}&-\frac{1}{|\mathcal{B}_{\mathrm{PBC}}|}\sum_{i\in\mathcal{B}_{\mathrm{PBC}}}\Bigl[y_i\log p_{\mathrm{BC}}(o_i)\\
&\quad+(1-y_i)\log\bigl(1-p_{\mathrm{BC}}(o_i)\bigr)\Bigr].
\end{aligned}
\label{eq:pbc-loss}
\end{equation}
Rollout data are partitioned by episode into disjoint training and
validation sets to prevent temporal leakage across adjacent frames. Once
validated, the PBC is frozen and used strictly for forward inference
during residual RL.

The predicted success probability maps linearly to an
observation-dependent residual regularization coefficient:
\begin{equation}
c(o)=c_{\min}+(c_{\max}-c_{\min})p_{\mathrm{BC}}(o),\; 0\le c_{\min}\le c_{\max},
\label{eq:regularization-coefficient}
\end{equation}
where \(c_{\min}\) and \(c_{\max}\) denote the lower and upper
dimensionless modulation bounds, respectively. High \(p_{\mathrm{BC}}(o)\)
drives \(c(o)\) toward \(c_{\max}\) to protect reliable dual-arm priors,
whereas low \(p_{\mathrm{BC}}(o)\) drives \(c(o)\) toward \(c_{\min}\)
to expand local correction freedom during pose and contact recovery.
Letting
\(\Delta a_\theta(o_i,a_i^{\mathrm{BC}})=\kappa\odot\tanh\bigl(\pi_\theta(o_i,a_i^{\mathrm{BC}})\bigr)\)
and
\(a_\theta(o_i,a_i^{\mathrm{BC}})=\clip\bigl(a_i^{\mathrm{BC}}+\Delta a_\theta(o_i,a_i^{\mathrm{BC}}),a_{\min},a_{\max}\bigr)\),
the actor minimizes
\begin{equation}
\begin{aligned}
\mathcal{L}_{\mathrm{actor}}(\theta)={}&-\frac{1}{B}\sum_{i=1}^{B}Q_{\phi_1}\bigl(o_i,a_\theta(o_i,a_i^{\mathrm{BC}})\bigr)\\
&+\frac{\lambda_{\mathrm{res}}}{B}\sum_{i=1}^{B}c(o_i)\bigl\|\Delta a_\theta(o_i,a_i^{\mathrm{BC}})\bigr\|_2^2,
\end{aligned}
\label{eq:actor-loss}
\end{equation}
where \(B\) is the mini-batch size and \(\lambda_{\mathrm{res}}\) scales
the global residual penalty. Notably, the PBC governs only the
regularization strength, while the action-value gradient of the critic
determines the correction direction.

\subsubsection{Soft-Stage PER with Dual-Arm Constraint
Information}\label{soft-stage-per-with-bimanual-constraint-information}

While adaptive residual regularization governs update conservatism,
learning efficiency in critical cooperative phases also hinges on replay
sampling. In long-horizon dual-arm trajectories, free-space motion
accounts for most steps, whereas relative-pose refinement, stage
transitions, and constraint recovery are brief. Uniform replay dilutes
these informative transitions, while standard PER \cite{r27} prioritizes
purely by TD error without encoding task stage or coordination
consistency. We therefore introduce Soft-Stage PER, which softly boosts
the sampling priority of critical cooperative transitions via three
complementary signals without discarding free-space data or switching
policies across stages.

The framework maintains an offline demonstration buffer
\(\mathcal{D}_{\mathrm{off}}\) and an online interaction buffer
\(\mathcal{D}_{\mathrm{on}}\), forming each mini-batch
\(\mathcal{B}=\mathcal{B}_{\mathrm{off}}\cup\mathcal{B}_{\mathrm{on}}\)
with equal halves
\(|\mathcal{B}_{\mathrm{off}}|=|\mathcal{B}_{\mathrm{on}}|=B/2\).
Demonstration samples are drawn uniformly, whereas online transitions
are prioritized using the following three components.
\begin{figure}[!t]
	\centering
	\includegraphics[width=0.8\columnwidth,height=\textheight,keepaspectratio]{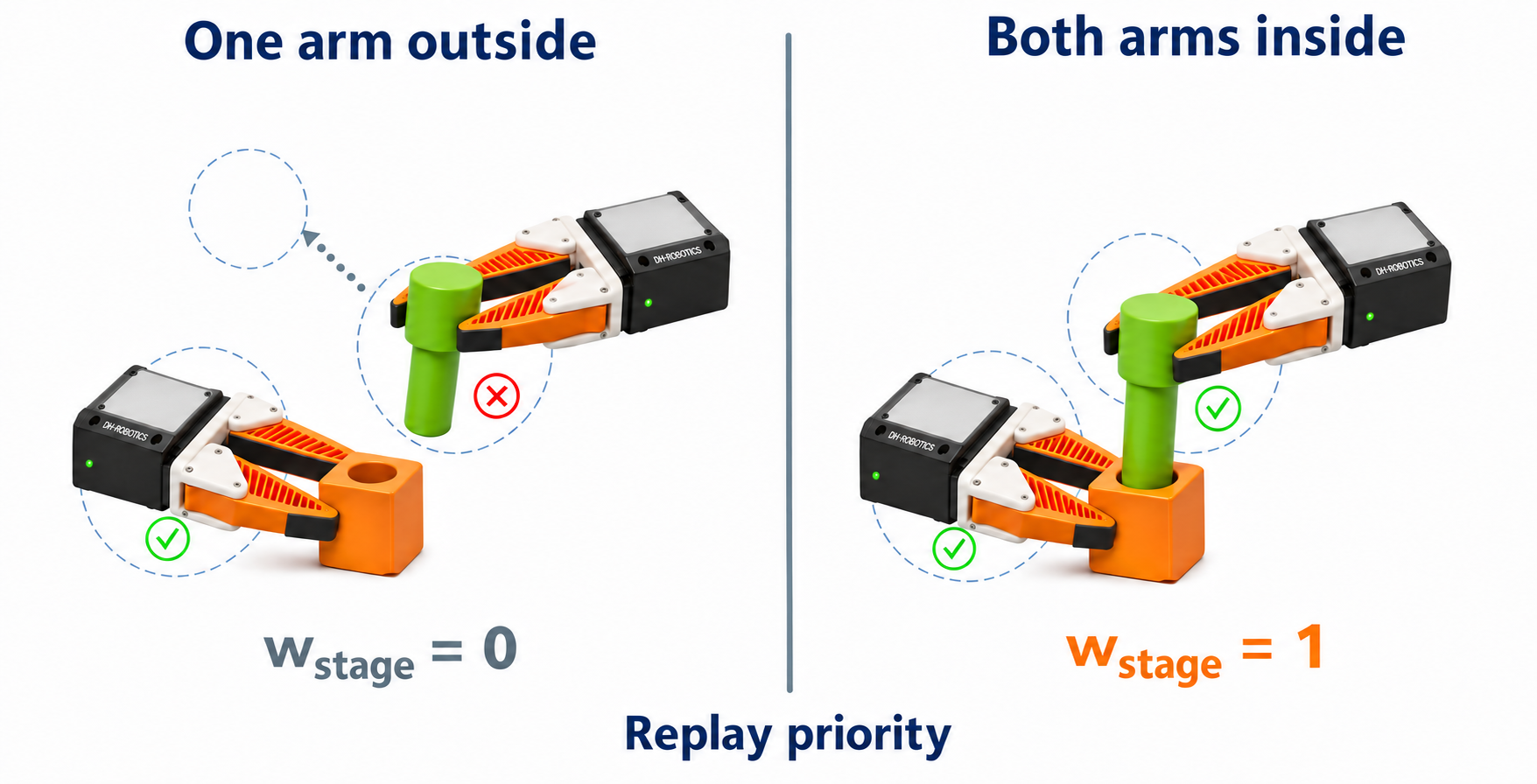}
	\caption{Illustration of the dual-arm task-stage
		weight.}\label{fig:stage-weight}
\end{figure}
\begin{figure}[!t]
	\centering
	\includegraphics[width=1\columnwidth,height=\textheight,keepaspectratio]{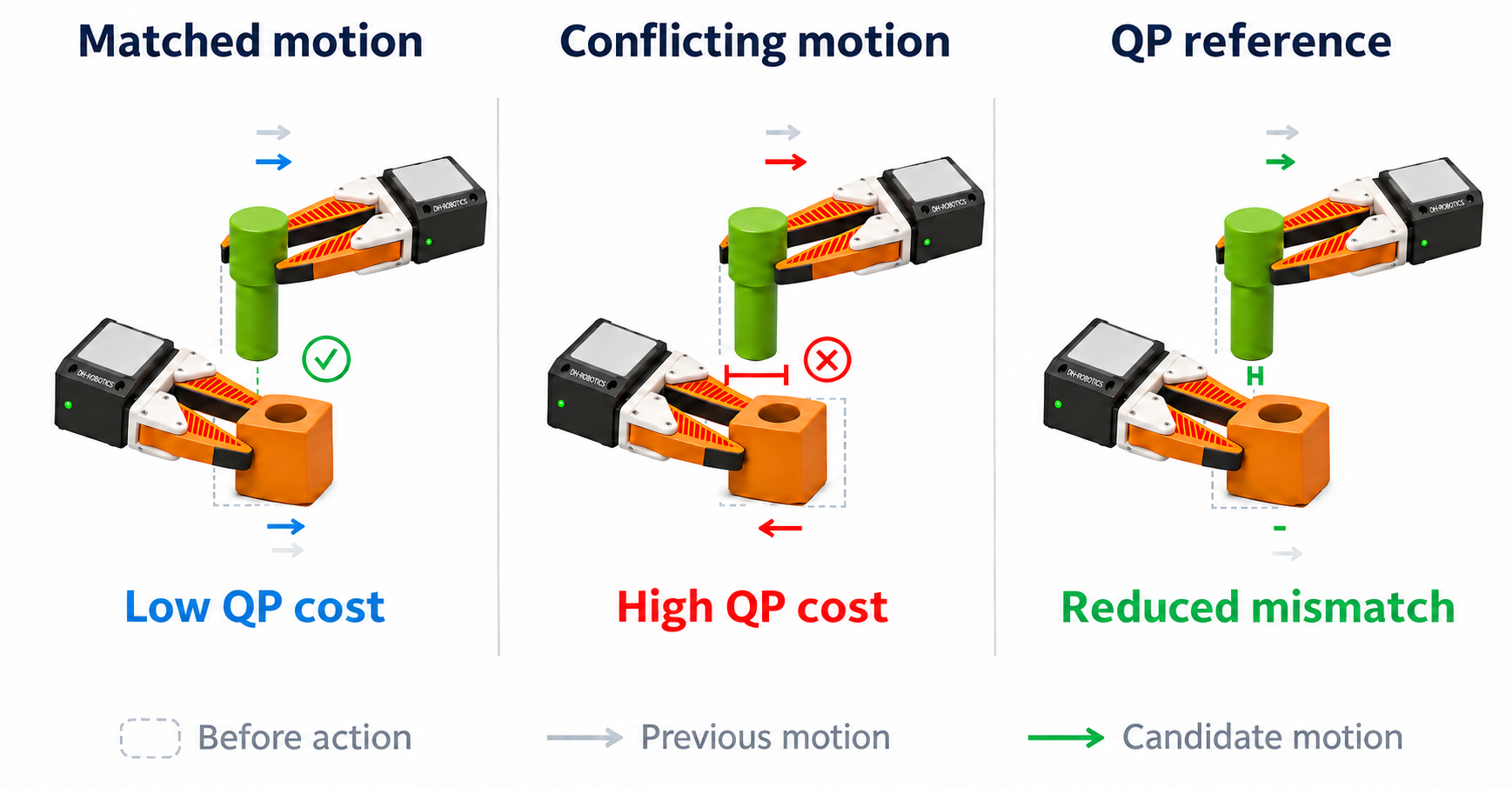}
	\caption{Illustration of the QP-based dual-arm constraint
		weight.}\label{fig:constraint-weight}
\end{figure}
\begin{algorithm}[!t]
	\caption{Success-Aware Residual TD3 with Soft-Stage PER}
	\label{alg:overall}
	%\footnotesize
	\setcounter{algline}{0}
	\noindent\textbf{Input:} $\mathcal{D}_{\mathrm{demo}}, \kappa, \gamma, B, \lambda_{\mathrm{res}}, c_{\min}, c_{\max}$, and PER parameters $(\alpha_{\mathrm{stage}}, \alpha_{\mathrm{constraint}}, \beta, \eta)$.\par\vspace{1pt}
	\noindent\textbf{Output:} Frozen base policy $\pi_{\mathrm{BC}}$ and residual actor $\pi_\theta$.\par\vspace{1.5pt}
	
	\algphase{Stage 1: Base Policy and PBC Pretraining}
	\algline{Train $\pi_{\mathrm{BC}}$ on $\mathcal{D}_{\mathrm{demo}}$ by minimizing $\mathcal{L}_{\mathrm{DP}}(\varphi)$ in (\ref{eq:diffusion-loss}); freeze $\varphi$.}
	\algline{Roll out $\pi_{\mathrm{BC}}$ to collect $(o_i, y_i)$ ($y_i\in\{0,1\}$); train $p_{\mathrm{BC}}$ via (\ref{eq:pbc-loss}); freeze $\psi$.}
	
	\algphase{Stage 2: Online Residual RL Fine-Tuning}
	\algline{Initialize $\pi_\theta, Q_{\phi_{1,2}}$ and target $\bar{\theta}, \bar{\phi}_{1,2}$; set $\mathcal{D}_{\mathrm{off}}\!\leftarrow\!\mathcal{D}_{\mathrm{demo}}$, $\mathcal{D}_{\mathrm{on}}\!\leftarrow\!\varnothing$.}
	\algline{\textbf{repeat}}
	\algline[0.8em]{Retrieve $a_t^{\mathrm{BC}}$ via (\ref{eq:queue}); compute $\Delta a_t$ via (\ref{eq:residual}) and $a_t$ via (\ref{eq:executed-action}).}
	\algline[0.8em]{Execute $a_t$, observe $(r_t, o_{t+1}, d_t)$; compute $g_t$ via (\ref{eq:stage-label}) and $w_t^{\mathrm{constraint}}$ via (\ref{eq:constraint-weight}).}
	\algline[0.8em]{Store $(o_t, a_t, r_t, o_{t+1}, d_t, a_t^{\mathrm{BC}}, a_{t+1}^{\mathrm{BC}}, g_t, w_t^{\mathrm{constraint}})$ in $\mathcal{D}_{\mathrm{on}}$ with initial priority $p_t$ via (\ref{eq:priority}) using the current maximal initial TD error.}
	\algline[0.8em]{Sample $\mathcal{B}_{\mathrm{off}}$ ($B/2$ uniformly from $\mathcal{D}_{\mathrm{off}}$) and $\mathcal{B}_{\mathrm{on}}$ ($B/2$ from $\mathcal{D}_{\mathrm{on}}$ via (\ref{eq:sampling-probability})); compute $\omega_i^{\mathrm{IS}}$ via (\ref{eq:importance-weight}) ($\omega_i^{\mathrm{IS}}\!=\!1$ for $\mathcal{B}_{\mathrm{off}}$).}
	\algline[0.8em]{For each $i\in\mathcal{B}$, compute $\widetilde{a}_{i+1}$ and $y_i^{\mathrm{TD}}$ via (\ref{eq:target-action})--(\ref{eq:td-target}).}
	\algline[0.8em]{Update $\phi_1, \phi_2$ by minimizing $\mathcal{L}_Q(\phi_1,\phi_2)$ in (\ref{eq:critic-loss}).}
	\algline[0.8em]{For each $i\in\mathcal{B}_{\mathrm{on}}$, compute $\delta_i$ via (\ref{eq:td-weight}) and update priority $p_i$ via (\ref{eq:priority}).}
	\algline[0.8em]{\textbf{if} delayed actor-update step \textbf{then}}
	\algline[1.6em]{Compute $c(o_i)$ via (\ref{eq:regularization-coefficient}) and update $\theta$ by minimizing $\mathcal{L}_{\mathrm{actor}}(\theta)$ in (\ref{eq:actor-loss}).}
	\algline[1.6em]{Polyak-update target parameters $\bar{\theta}, \bar{\phi}_{1,2}$.}
	\algline[0.8em]{\textbf{end if}}
	\algline{\textbf{until} interaction budget exhausted}
\end{algorithm}
\begin{figure*}[!t]
	\centering
	\includegraphics[width=0.85\linewidth]{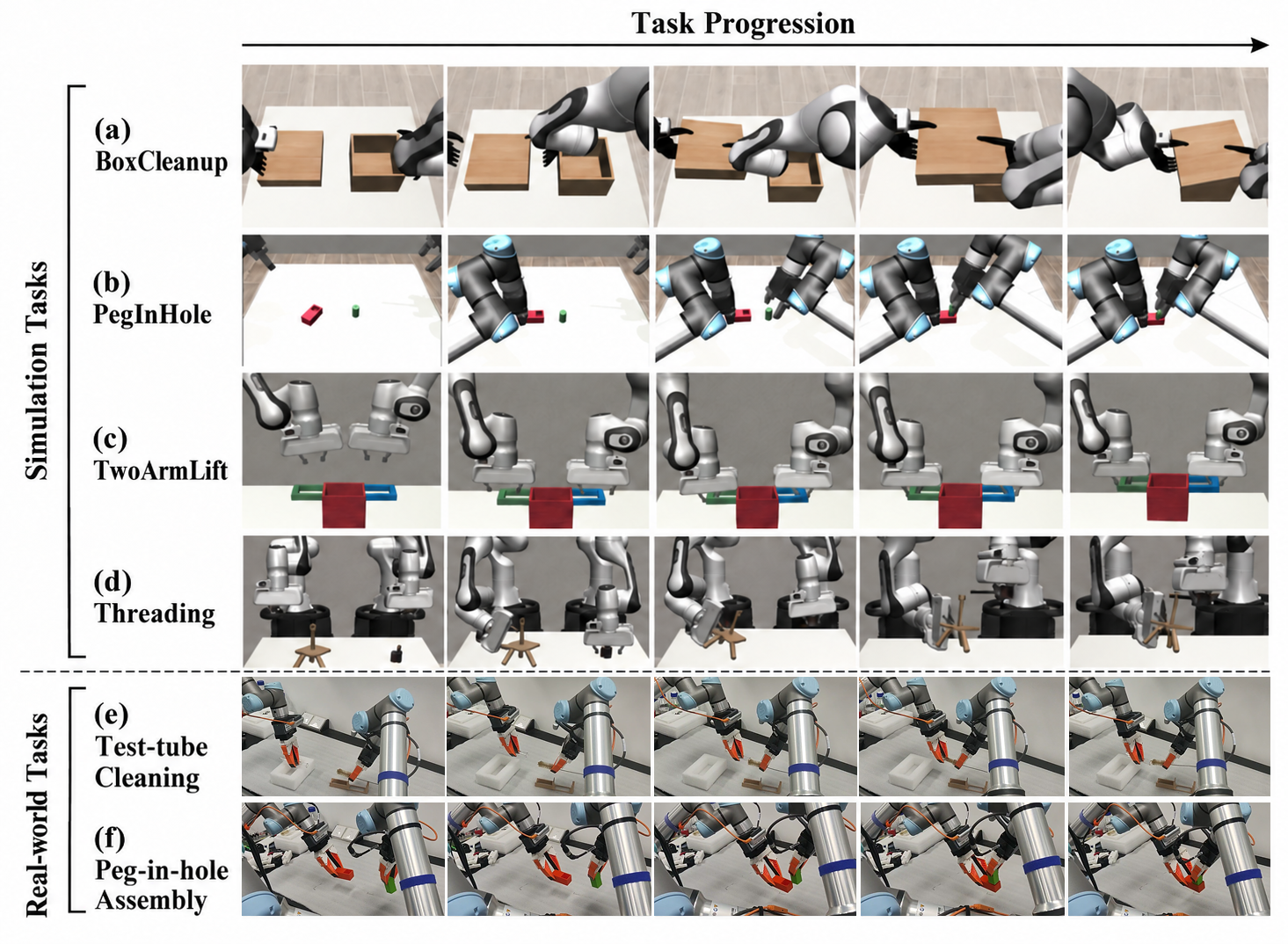}
	\caption{Manipulation sequences for the four simulated tasks and two real-robot tasks.}\label{fig:task-sequences}
\end{figure*}

\textbf{1) TD-Error Magnitude.} For an online transition \(i\), the mean
absolute twin-critic TD error is computed as
\begin{equation}
\delta_i=\frac{1}{2}\sum_{k=1}^{2}\left|Q_{\phi_k}(o_i,a_i)-y_i^{\mathrm{TD}}\right|,
\label{eq:td-weight}
\end{equation}
which directly captures the critic's value-fitting discrepancy and serves
as the base scale of the online replay priority.

\textbf{2) Task-Stage Weight.} Stage activation requires both
manipulators to satisfy geometric proximity simultaneously. Letting
\(d_t^L\) and \(d_t^R\) denote the distances from the left and right end
effectors to their respective stage targets at step \(t\), the joint
approach distance is \(d_t^{\mathrm{bi}}=\max(d_t^L,d_t^R)\). To
suppress measurement noise, consecutive steps satisfying the entry
threshold \(d_{\mathrm{enter}}\) are counted and latched into a
persistent stage indicator once the count reaches \(K\):
\begin{equation}
\begin{aligned}
n_t &= \begin{cases}
n_{t-1}+1, & d_t^{\mathrm{bi}}\le d_{\mathrm{enter}},\\
0, & d_t^{\mathrm{bi}}>d_{\mathrm{enter}},
\end{cases}\\
g_t &= g_{t-1}\lor\mathbb{I}[n_t\ge K],
\end{aligned}
\label{eq:stage-label}
\end{equation}
with \(n_0=0\) and \(g_0=0\) reset at the start of every episode. The
resulting binary indicator \(g_t\in\{0,1\}\) is stored with the
corresponding transition \(i\) as \(w_i^{\mathrm{stage}}=g_t\). As
illustrated in Fig. \ref{fig:stage-weight}, this label serves solely as
replay metadata; the robot executes the same composite
base-plus-residual policy across all stages.
\begin{table*}[!t]
	\caption{Tasks and Experimental Settings}
	\label{tab:settings}
	\centering
	\small
	\setlength{\tabcolsep}{4pt}
	\renewcommand{\arraystretch}{1.15}
	\renewcommand{\tabularxcolumn}[1]{m{#1}}
	\begin{tabularx}{\textwidth}{@{}c >{\centering\arraybackslash}m{1.18in} >{\raggedright\arraybackslash}X c c >{\raggedright\arraybackslash}X@{}}
		\toprule
		Setting & Task & Main Challenges & Horizon & Budget & Success Criterion \\
		\midrule
		Simulation & Two-arm\par Threading & Long-horizon coordination; needle--hole alignment and local recovery & 300 & 500k & Needle passes through the target hole and satisfies termination check. \\
		Simulation & Two-arm\par Box Cleanup & Multiobject manipulation; dual-arm task allocation; discrete stage switching & 300 & 500k & Box and lid manipulation reaches the target configuration. \\
		Simulation & Two-arm\par Lift & Synchronized grasping; object-pose stability during lifting & 700 & 1.5M & Target object is stably lifted to the specified height. \\
		Simulation & Two-arm\par Peg-in-hole & Small-clearance precision alignment; contact adjustment and insertion & 800 & 500k & Peg is inserted into the target hole to the specified depth. \\
		Real robot & Two-arm\par Peg-in-hole & Small-clearance precision alignment; contact adjustment and insertion & 500 & 100k & Peg is stably inserted to the specified depth. \\
		Real robot & Two-arm\par Tube Cleaning & Tool use; long-horizon sustained contact maintenance & 500 & 100k & Specified internal cleaning trajectory is completed. \\
		\bottomrule
	\end{tabularx}
\end{table*}

\textbf{3) Dual-Arm Constraint Weight.} To quantify closed-chain
coordination violations along each online trajectory, an unconstrained
quadratic-programming (QP) diagnostic evaluates the discrepancy between
the raw policy motion increment \(x_{\pi,t}\) and a reference increment
balancing closed-chain consistency and temporal smoothness:
\begin{equation}
\begin{aligned}
J_t^{\mathrm{QP}}=\min_x\;\Bigl\{&\tfrac{1}{2}\|x-x_{\pi,t}\|_2^2+\tfrac{\lambda_{\mathrm{close}}}{2}\|A_t x+e_t^{\mathrm{close}}\|_2^2\\
&+\tfrac{\lambda_{\mathrm{smooth}}}{2}\|x-x_{t-1}\|_2^2\Bigr\},
\end{aligned}
\label{eq:qp-objective}
\end{equation}
where \(e_t^{\mathrm{close}}\) is the closed-chain error computed from
the relative end-effector pose in (\ref{eq:relative-pose}), \(A_t\) maps
increments to the first-order constraint error, \(\lambda_{\mathrm{close}}\)
and \(\lambda_{\mathrm{smooth}}\) weight the constraint and smoothness
terms, and \(x_{t-1}\) is the motion increment at the preceding step.
Because (\ref{eq:qp-objective}) admits a closed-form solution and serves
strictly as a replay diagnostic without altering executed commands, it
incurs negligible overhead. Its optimal cost is normalized, clipped to
\([0,1]\) to prevent extreme outliers from dominating priority, and
stored for transition \(i\) as
\begin{equation}
w_i^{\mathrm{constraint}}=\clip\bigl(\Norm(J_t^{\mathrm{QP}}),0,1\bigr),
\label{eq:constraint-weight}
\end{equation}
where $\Norm(\cdot)$ denotes running-scale normalization. Larger \(w_i^{\mathrm{constraint}}\) highlights transitions with greater
dual-arm constraint mismatch, assigning them higher replay priority as
illustrated in Fig. \ref{fig:constraint-weight}.

Fusing the three components via multiplicative modulation of the base TD
error yields the composite online priority:
\begin{equation}
\begin{aligned}
p_i=(\delta_i+\epsilon_p)\bigl(&1+(\alpha_{\mathrm{stage}}-1)w_i^{\mathrm{stage}}\\
&+\alpha_{\mathrm{constraint}}w_i^{\mathrm{constraint}}\bigr),
\end{aligned}
\label{eq:priority}
\end{equation}
where \(\epsilon_p>0\) ensures a nonzero sampling probability for all
transitions, \(\alpha_{\mathrm{stage}}\ge 1\) is the multiplicative
stage-priority factor (retaining unit scale when \(w_i^{\mathrm{stage}}=0\)
and amplifying priority by \(\alpha_{\mathrm{stage}}\) when
\(w_i^{\mathrm{stage}}=1\)), and \(\alpha_{\mathrm{constraint}}\ge 0\)
weights the normalized closed-chain constraint boost. Keeping raw
\(\delta_i\) as the multiplicative base preserves the natural TD-error
scale of online priorities while preventing stage or constraint indicators
from overriding critic uncertainty. The
online sampling probability follows
\begin{equation}
P_{\mathrm{on}}(i)=\frac{p_i^\beta}{\sum_{j\in\mathcal{D}_{\mathrm{on}}}p_j^\beta},
\label{eq:sampling-probability}
\end{equation}
where \(\beta\) controls prioritization strength. To correct the
gradient bias induced by nonuniform replay, online importance-sampling
weights are normalized within each online sub-batch:
\begin{equation}
\widetilde{\omega}_i^{\mathrm{IS}}=\bigl(|\mathcal{D}_{\mathrm{on}}|P_{\mathrm{on}}(i)\bigr)^{-\eta},\qquad \omega_i^{\mathrm{IS}}=\frac{\widetilde{\omega}_i^{\mathrm{IS}}}{\frac{1}{|\mathcal{B}_{\mathrm{on}}|}\sum_{j\in\mathcal{B}_{\mathrm{on}}}\widetilde{\omega}_j^{\mathrm{IS}}},
\label{eq:importance-weight}
\end{equation}
where \(\eta\) controls bias correction, while uniformly sampled offline
demonstrations take \(\omega_i^{\mathrm{IS}}=1\). The weighted
twin-critic loss is
\begin{equation}
\mathcal{L}_Q(\phi_1,\phi_2)=\frac{1}{B}\sum_{i=1}^{B}\omega_i^{\mathrm{IS}}\sum_{k=1}^{2}\left(Q_{\phi_k}(o_i,a_i)-y_i^{\mathrm{TD}}\right)^2.
\label{eq:critic-loss}
\end{equation}

Balanced 50/50 batch mixing anchors updates on expert demonstrations,
while multidimensional prioritization concentrates online learning on
informative relative-pose, stage-transition, and closed-chain recovery
samples.

\subsection{Overall Algorithm}\label{overall-algorithm}

Algorithm \ref{alg:overall} summarizes the complete pretraining and
online residual fine-tuning pipeline. Diffusion Policy is first
pretrained on dual-arm demonstrations via (\ref{eq:diffusion-loss}) and
frozen. Independent base-policy rollouts then supervise the PBC via
(\ref{eq:pbc-loss}), after which the PBC is also frozen. During online
fine-tuning, residual TD3 learns per-step corrections via
(\ref{eq:residual})--(\ref{eq:td-target}), with the PBC modulating
residual regularization through (\ref{eq:regularization-coefficient})
and (\ref{eq:actor-loss}) and Soft-Stage PER prioritizing online
experience via (\ref{eq:priority})--(\ref{eq:critic-loss}). Delayed
actor updates and Polyak target averaging maintain optimization
stability.

At deployment, only the frozen base policy, action queue, residual
actor, and low-level robot controller are retained. Critics, the PBC,
stage labels, QP diagnostics, and replay buffers serve strictly during
training and add zero inference overhead to the deployed control loop,
preserving the global dual-arm prior while providing high-frequency
closed-loop adaptability in precision contact stages.

\section{Simulation and Real-Robot Experiments}\label{sec:experiments}

This section organizes simulation and real-robot experiments around five
core questions:
\begin{itemize}
\item 
  Can the proposed method improve dual-arm task success rates compared
  with a frozen pretrained diffusion policy, interactive imitation
  learning, and ordinary residual reinforcement learning?
\item 
  Is the proposed method consistently effective across tasks with
  substantially different manipulation structures and difficulty levels?
\item 
  What performance changes do PBC and Soft-Stage PER individually
  contribute, and can training-time mechanism statistics explain their
  effects?
\item
  Can the proposed method improve sample efficiency and training
  stability within a fixed interaction budget?
\item
  Do the improvements observed in simulation transfer reliably to a
  physical dual-arm robot platform?
\end{itemize}

The evaluation covers four simulated dual-arm benchmarks and two
physical dual-arm tasks spanning long-horizon continuous alignment,
multiobject discrete stage switching, synchronized lifting,
tight-clearance contact insertion, and long-horizon tool manipulation.

\subsection{Experimental Setup}\label{experimental-setup}
\begin{figure}[!t]
	\centering
	\includegraphics[width=0.95\columnwidth]{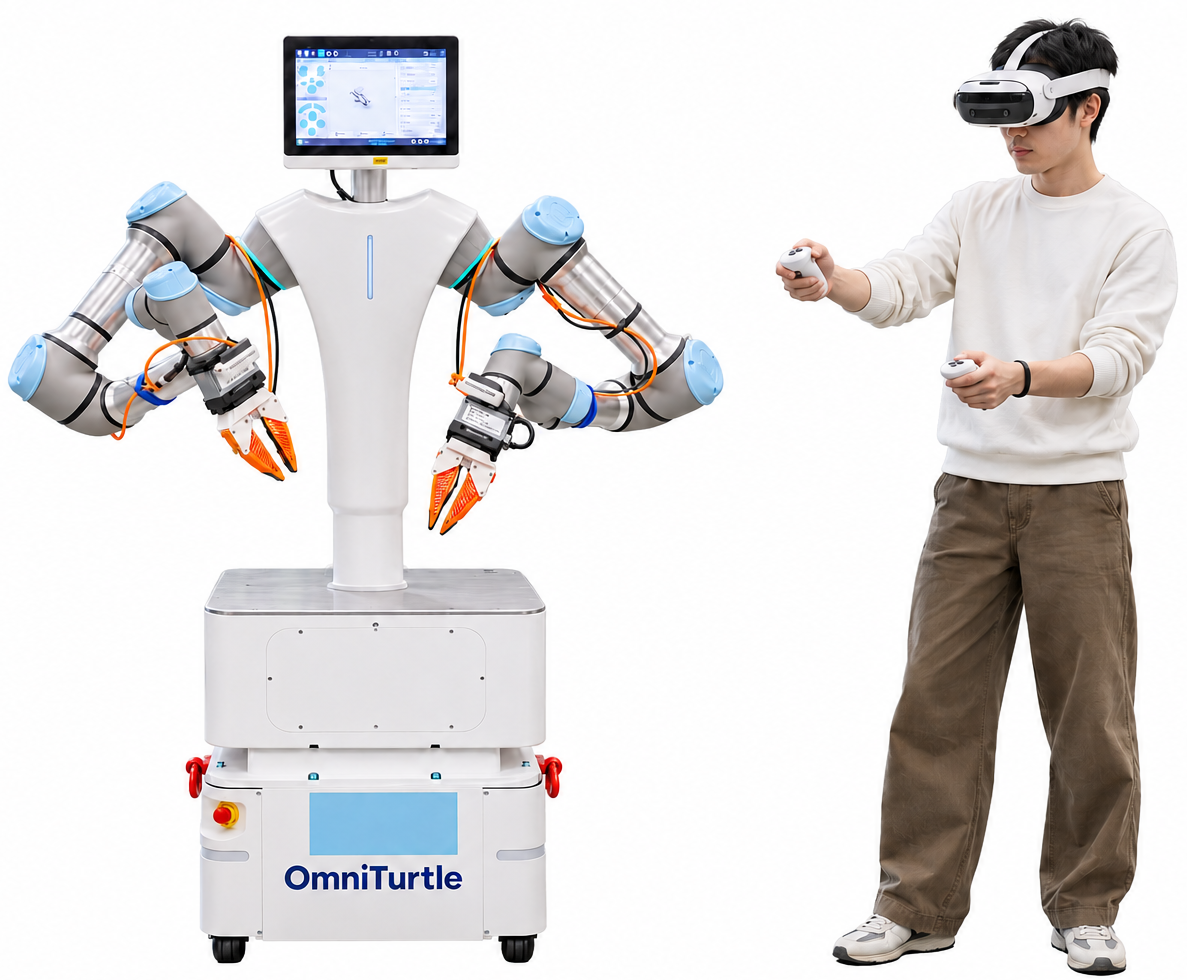}
	\caption{Dual-arm UR7e physical robot platform and Pico VR teleoperation setup.}\label{fig:platform}
\end{figure}
\subsubsection{Simulation and Real-Robot Task
Settings}\label{simulation-and-real-robot-task-settings}

Simulations are built on the MuJoCo physics engine~\cite{r30} and
Robosuite/DexMimicGen environments~\cite{r31,r32}, comprising Two-arm Threading,
Two-arm Box Cleanup, Two-arm Lift, and Two-arm Peg-in-hole (manipulation
progressions are shown in Fig.~\ref{fig:task-sequences}(a)--(d);
challenges, episode horizons, interaction budgets, and success criteria
are listed in Table \ref{tab:settings}). All simulation tasks use a
single environment for online interaction so that budgets remain
comparable to real-robot conditions. The high-level policy receives only
multiview RGB images and robot proprioception under sparse binary
completion rewards, while low-level contact interaction relies on the
physics engine's compliant contact response. Geometric quantities used
to construct stage labels and QP diagnostics serve strictly as replay
metadata, neither entering policy observations nor altering environment
rewards.

As shown in Fig. \ref{fig:platform}, the physical platform integrates
two UR7e manipulators, parallel grippers with compliant fingers,
multiple RealSense cameras, and a shared workbench; demonstrations for
hardware and custom simulation tasks are collected via Pico VR teleoperation.
Two-arm Peg-in-hole evaluates dual-arm alignment and insertion under
varying initial relative poses (Fig.~\ref{fig:task-sequences}(f)), while
Two-arm Tube Cleaning requires sustained contact coordination between a
glass test tube and a cleaning brush (Fig.~\ref{fig:task-sequences}(e)). High-level visuomotor
policy inference runs asynchronously at 15 Hz (corresponding to up to
\(\approx 33\ \mathrm{s}\) over the 500-step horizon), while low-level
servoing and admittance control operate at 125 Hz, leveraging UR7e
built-in force/torque feedback to absorb local contact impacts. The
pretrained diffusion base policy receives RGB images from three camera
views and a 26-dimensional proprioceptive state, outputting 16-dimensional
dual-arm end-effector pose increments and gripper commands (3-D
translation, 4-D quaternion orientation, and 1-D gripper command per
arm). During online fine-tuning, the residual actor freezes the base
policy and outputs 14-dimensional pose-only residual corrections
(zero-padded on the two gripper channels in \eqref{eq:executed-action}) so that continuous dual-arm pose
refinement does not disrupt the base policy's grasp timing. While residual clipping bounds per-step corrections, violating workspace limits or joint velocity/torque bounds terminates an episode immediately and counts it as a failure.

\subsubsection{Baselines}\label{baselines}

We compare three representative external baselines spanning distinct
learning paradigms against our complete method.
\begin{itemize}
\item
  \textbf{Diffusion Policy} \cite{r7}: deploys the frozen pretrained
  diffusion policy directly without online updates to establish the
  offline imitation reference.
\item
  \textbf{DAgger} \cite{r28}: queries expert actions online at
  policy-visited states and aggregates data to retrain the imitation
  policy, comparing interactive imitation against sparse-reward residual
  fine-tuning.
\item
  \textbf{RLPD} \cite{r22}: mixes offline demonstrations with online
  experience at a high update-to-data ratio without freezing a
  base-policy generator, comparing demonstration-assisted RL against
  frozen-prior residual learning.
\end{itemize}

All compared methods share identical observation interfaces, evaluation
criteria, and task budgets.

\subsubsection{Ablation Variants}\label{ablation-variants}

To isolate the individual contributions and combined effect of the two
proposed components---PBC adaptive residual regularization and
Soft-Stage PER---within the same frozen-prior residual RL framework, we
construct a progressive three-variant ablation sequence:
\begin{itemize}
\item
  \textbf{Residual TD3} \cite{r26}: freezes the same pretrained
  diffusion base policy and learns bounded per-step residuals via TD3
  with fixed-weight L2 regularization and uniform sampling over the
  offline and online replay buffers. Removing both PBC and Soft-Stage
  PER establishes the vanilla residual-RL baseline (and is also
  evaluated alongside the external baselines on the physical platform in
  Section~\ref{sec:real-world}).
\item
  \textbf{Residual TD3 + PBC}: builds on Residual TD3 by replacing the
  fixed residual L2 penalty with the frozen PBC to continuously modulate
  regularization strength according to observation-dependent base-policy
  reliability, while retaining uniform online replay. Comparing this
  variant against Residual TD3 isolates the effect of state-adaptive
  residual regularization.
\item
  \textbf{Ours (Residual TD3 + PBC + Soft-Stage PER)}: further equips
  Residual TD3 + PBC with Soft-Stage PER, modulating TD error with
  dual-arm task-stage gating and normalized QP-based closed-chain
  constraint diagnostics to prioritize critical online transitions. Comparing it against Residual TD3 + PBC isolates
  the marginal gain of stage- and constraint-aware prioritized replay
  and reveals its synergy with PBC.
\end{itemize}

By adding PBC and Soft-Stage PER incrementally atop the same frozen base
policy, this sequence attributes performance changes directly to each
proposed component.
\begin{table}[!t]
	\caption{Key Hyperparameters Used in Training}
	\label{tab:hyperparameters}
	\centering
	\footnotesize
	\setlength{\tabcolsep}{4pt}
	\renewcommand{\arraystretch}{1.15}
	\begin{tabularx}{\columnwidth}{@{} >{\raggedright\arraybackslash}X c c @{}}
		\toprule
		Hyperparameter & Symbol & Value / Range \\
		\midrule
		Action chunk length & $H$ & $20$ \\
		Residual action scale & $\kappa$ & $0.05$--$0.20$ \\
		PBC regularization lower bound & $c_{\min}$ & $0.25$ \\
		PBC regularization upper bound & $c_{\max}$ & $1.0$ \\
		Global residual regularization weight & $\lambda_{\mathrm{res}}$ & $1.0$ \\
		Stage-entry distance threshold & $d_{\mathrm{enter}}$ & $0.05\ \mathrm{m}$ \\
		Consecutive stage-trigger steps & $K$ & $3$ \\
		Stage priority multiplier & $\alpha_{\mathrm{stage}}$ & $1.5$ \\
		Constraint priority weight & $\alpha_{\mathrm{constraint}}$ & $1.5$ \\
		Prioritization exponent & $\beta$ & $0.6$ \\
		Importance-sampling exponent & $\eta$ & $0.4$ (fixed) \\
		Discount factor & $\gamma$ & $0.995$ \\
		Mini-batch size & $B$ & $256$ \\
		Offline-to-online batch ratio & $|\mathcal{B}_{\mathrm{off}}|:|\mathcal{B}_{\mathrm{on}}|$ & $1:1$ \\
		\bottomrule
	\end{tabularx}
\end{table}
\subsubsection{Training and Evaluation Protocol}\label{training-and-evaluation-protocol}
\textbf{Simulation protocol.} For each simulated task, every compared
method is trained independently across three random seeds within the
unified interaction budget in Table~\ref{tab:settings}. Every 10k steps,
deterministic evaluation is run with exploration noise disabled (30--60
episodes per checkpoint depending on the benchmark) to record learning
curves. Applying the same selection rule uniformly across all baselines
and ablation variants, the best-performing seed among the three runs is
reported for learning-curve comparison (with pointwise 95\% Wilson
confidence intervals over its per-checkpoint evaluation episodes) and its
final frozen policy is evaluated over 20 independent deterministic
episodes on shared initial states to compute the final success rate (SR). For the baseline comparison
against Diffusion Policy, DAgger, and RLPD, external baselines adopt
their standard training configurations under identical observation
interfaces and interaction budgets, while our residual RL framework uses
the core training hyperparameters summarized in
Table~\ref{tab:hyperparameters}. For the ablation study, Residual TD3,
Residual TD3 + PBC, and our method follow the same evaluation protocol
and share identical frozen base policies, network architectures, and
training hyperparameters (Table~\ref{tab:hyperparameters}), differing
only in module configuration; PBC is trained on 500 independent frozen
base-policy rollouts with episode-disjoint training/validation splits
and remains frozen during fine-tuning.

\textbf{Real-robot protocol.} Online residual fine-tuning on the
dual-UR7e platform uses an interaction budget of approximately 100k
steps with the base policy frozen. All compared methods are evaluated
sequentially on the same initial states sampled from a predefined
distribution, with 20 independent trials per method per task, uniform
resets, and geometric completion verification by an experimenter.
\begin{figure}[!t]
	\centering
	\includegraphics[width=1\columnwidth,height=\textheight,keepaspectratio]{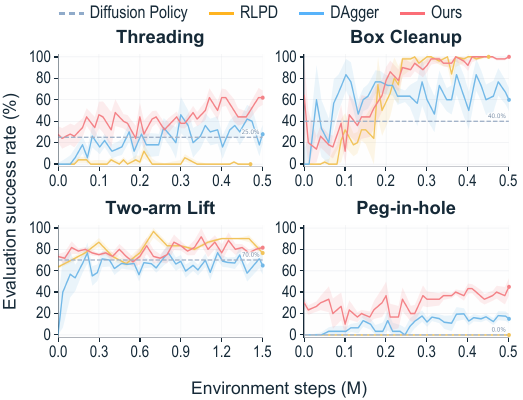}
	\caption{Training-time evaluation success rates on four simulated tasks.
		Dashed lines denote the 20-episode independent evaluation SR of the
		frozen base policy; solid curves show the best-performing seed among
		three training runs per method, and shaded bands denote pointwise 95\%
		Wilson confidence intervals over the per-checkpoint evaluation episodes
		of that run (30--60 episodes per checkpoint).}\label{fig:main-curves}
\end{figure}
\begin{table}[!t]
	\caption{20-Episode Evaluation SR and Common-Interval NAUC for Four Methods on Four Simulated Tasks}
	\label{tab:main-results}
	\centering
	\footnotesize
	\setlength{\tabcolsep}{1.8pt}
	\renewcommand{\arraystretch}{1.15}
	\renewcommand{\tabularxcolumn}[1]{m{#1}}
	\begin{tabularx}{\columnwidth}{@{}>{\centering\arraybackslash}m{0.68in} *{4}{>{\centering\arraybackslash}X}@{}}
		\toprule
		Method & Threading & Box\par Cleanup & Lift & Peg-in-\par hole \\
		\midrule
		Diffusion~\cite{r7} & 25.0\%/-- & 40.0\%/-- & 70.0\%/-- & 0.0\%/-- \\
		DAgger~\cite{r28} & 40.0\%/0.216 & 70.0\%/0.582 & 75.0\%/0.541 & 15.0\%/0.047 \\
		RLPD~\cite{r22} & 0.0\%/0.015 & 95.0\%/0.600 & \textbf{85.0\%}/0.716 & 0.0\%/0.000 \\
		\textbf{Ours} & \textbf{60.0\%}/\textbf{0.425} & \textbf{100.0\%}/\textbf{0.683} & \textbf{85.0\%}/\textbf{0.773} & \textbf{50.0\%}/\textbf{0.219} \\
		\bottomrule
	\end{tabularx}
	\par\smallskip
	\begin{minipage}{\columnwidth}\footnotesize
		Note: Each cell reports SR/NAUC, where SR is the success percentage over 20 independent deterministic evaluation episodes of each method's best-performing final frozen policy among three random seeds, and NAUC is the trapezoidal integral of that run's training-time evaluation SR (0--1 fraction) divided by the common statistical interval length. The frozen base policy only reports SR.
	\end{minipage}
\end{table}
\begin{figure}[!t]
	\centering
	\includegraphics[width=1\columnwidth,height=\textheight,keepaspectratio]{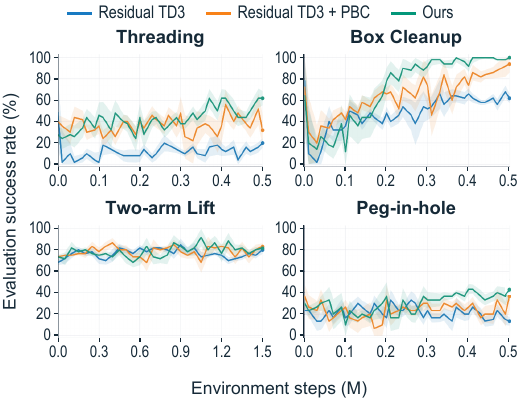}
	\caption{Ablation learning curves for three variants on four simulated
		tasks. Solid curves show the best-performing seed among three training
		runs per variant, and shaded bands denote pointwise 95\% Wilson
		confidence intervals over the per-checkpoint evaluation episodes of
		that run (30--60 episodes per checkpoint).}\label{fig:ablation-curves}
\end{figure}

\subsection{Simulation Results}\label{simulation-results}

\subsubsection{Overall Comparison with
Baselines}\label{overall-comparison-with-baselines}
Fig.~\ref{fig:main-curves} displays the training-time evaluation
curves across the four simulated benchmarks, and Table
\ref{tab:main-results} reports the 20-episode final SRs and
common-interval normalized areas under the learning curve (NAUCs).
\begin{table}[!t]
	\caption{20-Episode Evaluation SR and 0--500k NAUC for Three Ablation Variants}
	\label{tab:ablation}
	\centering
	\footnotesize
	\setlength{\tabcolsep}{3pt}
	\renewcommand{\arraystretch}{1.15}
	\begin{tabularx}{\columnwidth}{@{}c >{\centering\arraybackslash}X cc@{}}
		\toprule
		Task & Method & SR & NAUC \\
		\midrule
		\multirow{3}{*}{Threading} & Residual TD3~\cite{r26} & 15.0\% & 0.106 \\
		& Residual TD3 + PBC & 30.0\% & 0.374 \\
		& \textbf{Ours (PBC + Soft-Stage PER)} & \textbf{60.0\%} & \textbf{0.433} \\
		\midrule
		\multirow{3}{*}{Box Cleanup} & Residual TD3~\cite{r26} & 65.0\% & 0.482 \\
		& Residual TD3 + PBC & 90.0\% & 0.629 \\
		& \textbf{Ours (PBC + Soft-Stage PER)} & \textbf{100.0\%} & \textbf{0.713} \\
		\bottomrule
	\end{tabularx}
	\par\smallskip
	\begin{minipage}{\columnwidth}\footnotesize
		Note: SR follows the same best-of-three-seed 20-episode deterministic evaluation protocol as Table~\ref{tab:main-results}. Unlike the common-interval NAUC in Table~\ref{tab:main-results}, NAUC here is computed over the full 0--500k training budget shared by all three ablation variants.
	\end{minipage}
\end{table}

From Table~\ref{tab:main-results} and Fig.~\ref{fig:main-curves}, our
method achieves the highest 20-episode SR and common-interval NAUC
across all four tasks, and the cross-task contrast reveals clear
mechanistic differences across the learning paradigms. Moreover, the
training-time learning trajectories in Fig.~\ref{fig:main-curves} are
fully consistent with the summary metrics in Table~\ref{tab:main-results}:
leveraging the frozen diffusion prior enables our method to start near
or above the base-policy level (dashed line) and climb steadily with
relatively tight confidence bands, avoiding the zero-start cold
exploration phase observed in RLPD and DAgger.

On tight-tolerance continuous-alignment and insertion tasks (Threading
and Peg-in-hole), Fig.~\ref{fig:main-curves} shows that RLPD remains
flat near 0\% throughout the entire 0.5M-step budget under sparse
rewards without a frozen prior, while DAgger oscillates at low success
rates (below 45\% on Threading and 20\% on Peg-in-hole) due to
open-loop alignment error accumulation. By contrast, our method
leverages the frozen diffusion prior and per-time-step residual
feedback to trend steadily upward over training, matching
Table~\ref{tab:main-results} where it increases Threading SR over the
base policy to 60.0\% (NAUC 0.425) and elevates Peg-in-hole---where the
base policy fails completely---to 50.0\% (NAUC 0.219). On tasks with
wider free-space exploration margins (Box Cleanup) or a strong base
prior (Lift), RLPD achieves high final completion rates via
demonstration mixing after overcoming its initial warm-up phase
(catching up after roughly 0.20M steps on Box Cleanup), while DAgger
rises early on Box Cleanup before saturating with heavy oscillation
between 50\% and 80\%. In contrast, our method converges smoothly near
100\% on Box Cleanup and remains consistently within the 75\%--90\%
band across the 1.5M-step budget on Lift, exhibiting faster convergence
and superior cumulative learning efficiency through prior preservation
and state-adaptive regularization (reaching 100.0\% evaluation SR on
Box Cleanup and the highest NAUC on Lift at 0.773 despite tying RLPD in
final SR at 85.0\%).

Overall, both the learning curves in Fig.~\ref{fig:main-curves} and the
quantitative comparisons in Table~\ref{tab:main-results} align with the
design principle of Section~\ref{sec:method}: retaining global
coordination priors while learning per-time-step closed-loop
corrections. The variation in absolute gains reflects each task's
contact complexity and remaining headroom above initial base-policy
competence, while our method consistently leads in both completion rate
and sample efficiency across distinct dual-arm structures.
\begin{figure}[!t]
	\centering
	\includegraphics[width=1\columnwidth,height=\textheight,keepaspectratio]{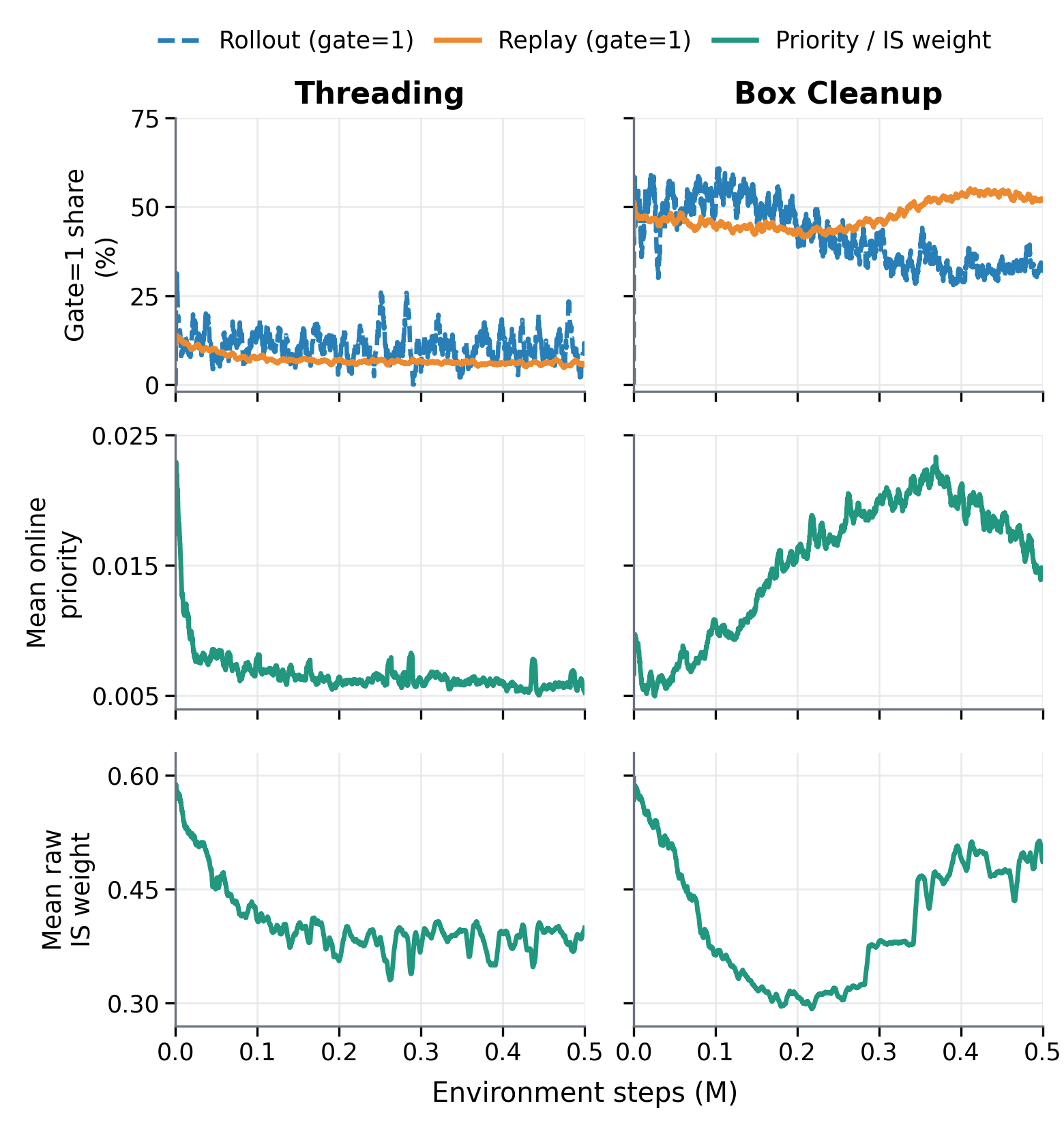}
	\caption{Soft-Stage PER replay statistics (left: Threading; right: Box
		Cleanup). Top to bottom: proportion of \(\text{gate}=1\) samples in
		environment rollouts versus replay batches; mean online priority; and
		mean raw importance-sampling weight.}\label{fig:replay-statistics}
\end{figure}
\subsubsection{Ablation Studies and Mechanism
Analysis}\label{sec:ablation}

Fig.~\ref{fig:ablation-curves} shows learning curves across all four
tasks, and Table~\ref{tab:ablation} summarizes 20-episode SRs and full
0--500k NAUCs on Threading and Box Cleanup. As shown in
Table~\ref{tab:ablation}, replacing fixed-weight L2 regularization with
PBC increases 0--500k NAUC by 0.268 on Threading and 0.147 on Box
Cleanup, driving the bulk of cumulative performance improvement; adding
Soft-Stage PER further improves NAUC on both tasks while elevating
final SRs to 60.0\% and 100.0\%. In the lower row of
Fig.~\ref{fig:ablation-curves}, all three variants remain stable within
75\%--85\% on high-baseline Lift, whereas on tight-clearance
Peg-in-hole, our method clearly separates above both Residual TD3 and
single-module PBC in the second half, demonstrating stronger late-stage
precision recovery.
\begin{figure}[!t]
	\centering
	\includegraphics[width=1\columnwidth,height=\textheight,keepaspectratio]{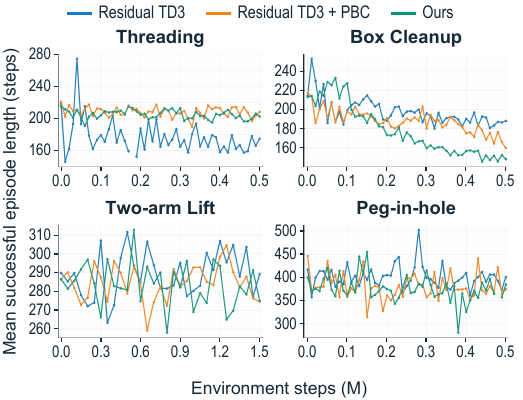}
	\caption{Mean successful-episode length across four simulated tasks for
		three ablation variants.}\label{fig:episode-length}
\end{figure}
\paragraph{Regularization Effect of
PBC}\label{regularization-effect-of-pbc}
\begin{figure}[!tbp]
\centering
\includegraphics[width=1\columnwidth,height=\textheight,keepaspectratio]{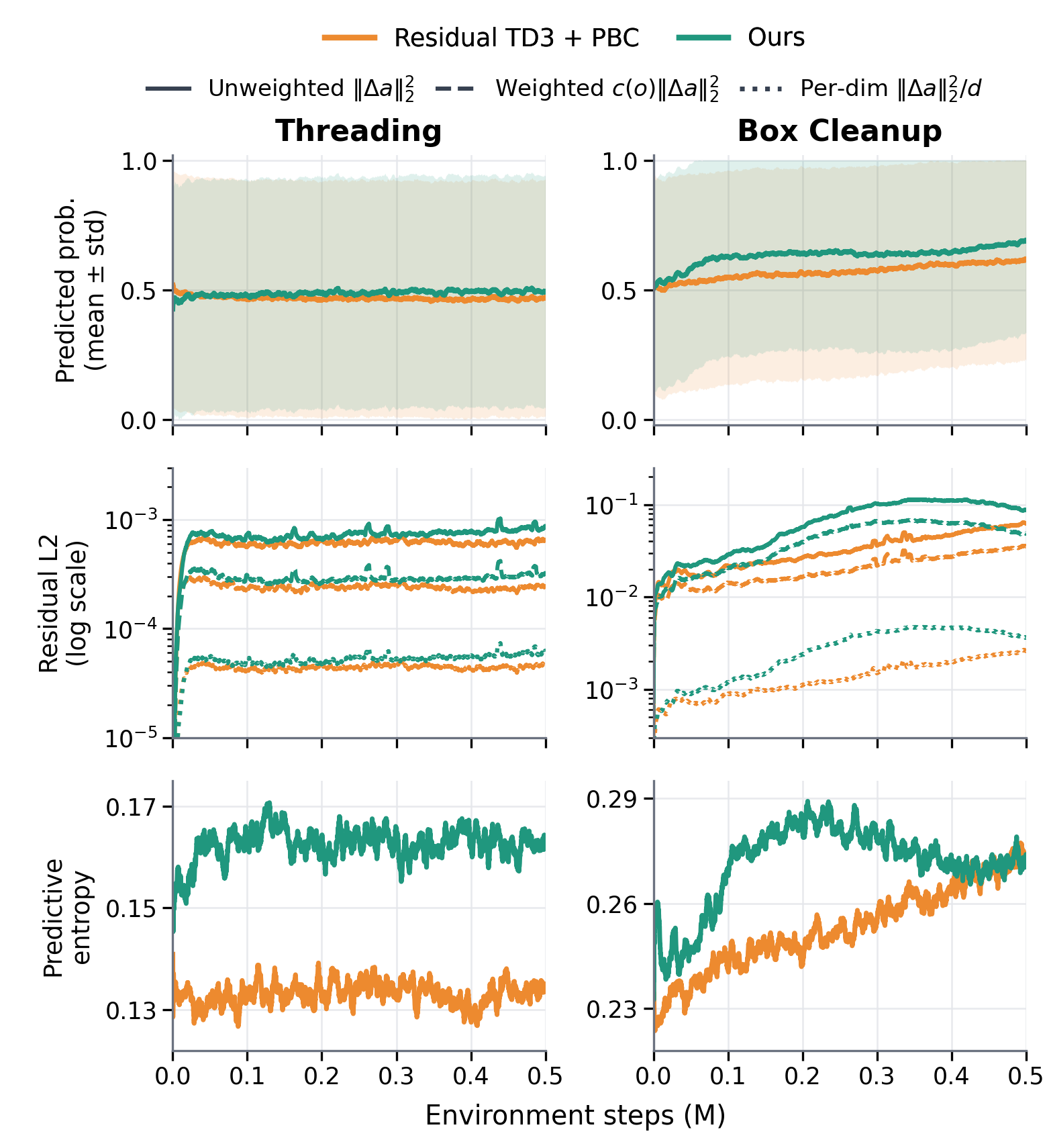}
\caption{PBC regularization statistics (left: Threading; right: Box
Cleanup). Top to bottom: batch mean and standard deviation of predicted
base-policy success probability; residual L2 statistics on a log scale
(unweighted sum \(\|\Delta a\|_2^2\), PBC-weighted
\(c(o)\|\Delta a\|_2^2\), and per-dimension mean
\(\|\Delta a\|_2^2/d\)); and PBC predictive
entropy.}\label{fig:pbc-statistics}
\end{figure}

Fig.~\ref{fig:pbc-statistics} tracks PBC predicted probabilities,
residual L2 statistics, and predictive entropy during fine-tuning. In
the top row, the time-averaged within-batch probability standard
deviation stays within 0.379--0.456 across tasks and variants,
confirming that frozen PBC actively differentiates reliable states from
error-prone contact states within each update rather than collapsing
into a uniform penalty. In the middle row comparing unweighted
\(\|\Delta a\|_2^2\), PBC-weighted \(c(o)\|\Delta a\|_2^2\), and
per-dimension \(\|\Delta a\|_2^2/d\) (\(d=14\) on Threading and \(d=24\)
on Box Cleanup, matching each task's residual action dimension), the
weighted-to-unweighted cost ratio remains consistently lower than the
corresponding mean regularization multiplier on both tasks,
quantitatively confirming that larger residuals concentrate in
low-probability contact states while high-probability states remain
tightly anchored to the base prior.

Moreover, the bottom row of Fig. \ref{fig:pbc-statistics} highlights
clear cross-module synergy: our method consistently maintains higher batch
predictive entropy than single-module PBC on both tasks, confirming that
Soft-Stage PER shifts updates toward higher-uncertainty alignment and
stage-transition boundaries where state-adaptive regularization is most
beneficial.

\paragraph{Mechanism of Soft-Stage
PER}\label{mechanism-of-soft-stage-per}

Partitioning Box Cleanup's 500k budget into first-half (0--250k) and
second-half (250k--500k) spans shows that our method trails PBC slightly in
first-half NAUC before surging to 0.9628 in the second half (+0.084
full-interval net gain). This dynamic directly mirrors the top-right
panel of Fig. \ref{fig:replay-statistics}: beyond 0.20M steps, as faster
execution compresses natural rollout \(\text{gate}=1\) occupancy to
30\%--35\%, Soft-Stage PER continuously enriches replay
\(\text{gate}=1\) samples to 50\%--55\%, preventing late-stage dilution
of critical stage-transition experience.

Conversely, the top-left panel of Fig. \ref{fig:replay-statistics} shows
a lower replay \(\text{gate}=1\) proportion than rollout share on
Threading, while still yielding a 30.0\% SR gain and 0.059 full-interval
NAUC increase. Because Threading exhibits pronounced TD errors and QP
closed-chain deviations during its long-horizon approach prior to the
fine-entry threshold (\(\text{gate}=0\)), modulating TD error with task stage and normalized constraint diagnostics prevents over-biasing toward a single binary stage gate. Meanwhile, the middle and bottom rows of Fig.
\ref{fig:replay-statistics} show that mean online priorities and raw
importance weights remain stable across both tasks, maintaining
well-conditioned off-policy critic updates after batch normalization.

\paragraph{Successful-Episode Length and Execution
Efficiency}\label{successful-episode-length-and-execution-efficiency}

Fig.~\ref{fig:episode-length} plots mean successful-episode lengths
across all four benchmarks. On Box Cleanup, Lift, and Peg-in-hole, our
method simultaneously improves completion rate and trajectory
compactness: 500k Box Cleanup length decreases monotonically from
Residual TD3 to PBC and our method, reducing stage-transition
hesitation; 1.5M Lift length is shortened by \(\approx 5.0\%\) relative
to Residual TD3; and full-span Peg-in-hole length drops monotonically
with module additions, reflecting a more efficient contact search.

On Threading, PBC and our method exhibit longer conditional successful
lengths than low-SR Residual TD3, because the latter succeeds mostly on
easy initial alignments whereas PBC and our method solve harder offsets
requiring local retreat and realignment. Even while doubling SR over
PBC, our method further shortens successful-episode length by 2.80\%
relative to PBC, confirming reduced unproductive exploration during
precision alignment.

Together, Table \ref{tab:ablation} and Figs.
\ref{fig:ablation-curves}--\ref{fig:episode-length} confirm that
Soft-Stage PER and PBC act along orthogonal dimensions---experience
sampling distribution versus policy-objective regularization. Focusing
finite off-policy updates on high-entropy, high-TD-error, and
stage-/constraint-critical transitions while adapting residual penalties
to state-dependent base-policy reliability yields consistent
complementary gains across both continuous-alignment and
discrete-multistage dual-arm tasks.

\subsection{Real-Robot Experiments}\label{sec:real-world}
\begin{figure}[!t]
	\centering
	\begin{minipage}[b]{0.49\columnwidth}
		\centering
		\includegraphics[width=\linewidth]{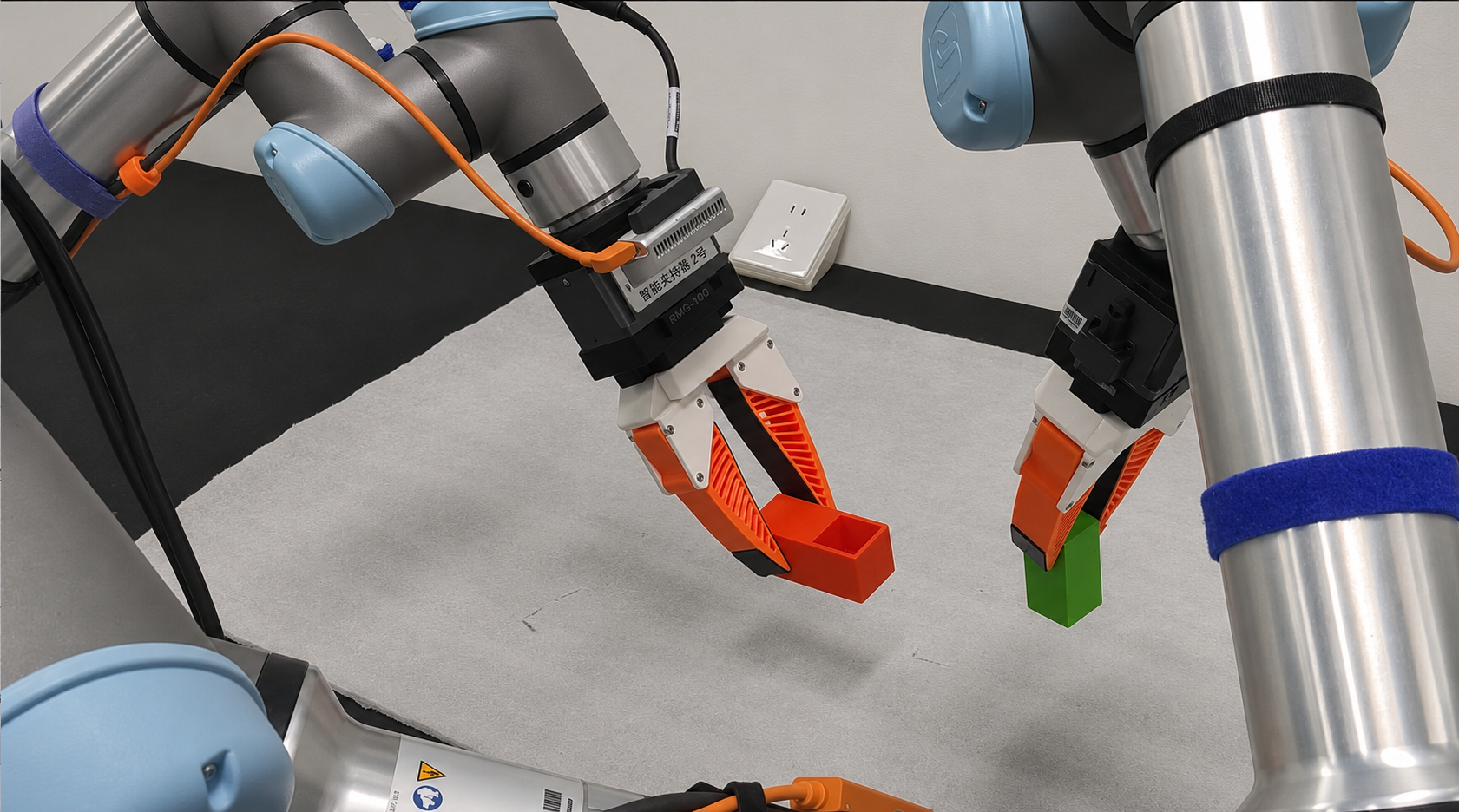}\\[-1pt]
		{\footnotesize (a) Peg-in-hole assembly}
	\end{minipage}\hfill
	\begin{minipage}[b]{0.49\columnwidth}
		\centering
		\includegraphics[width=\linewidth]{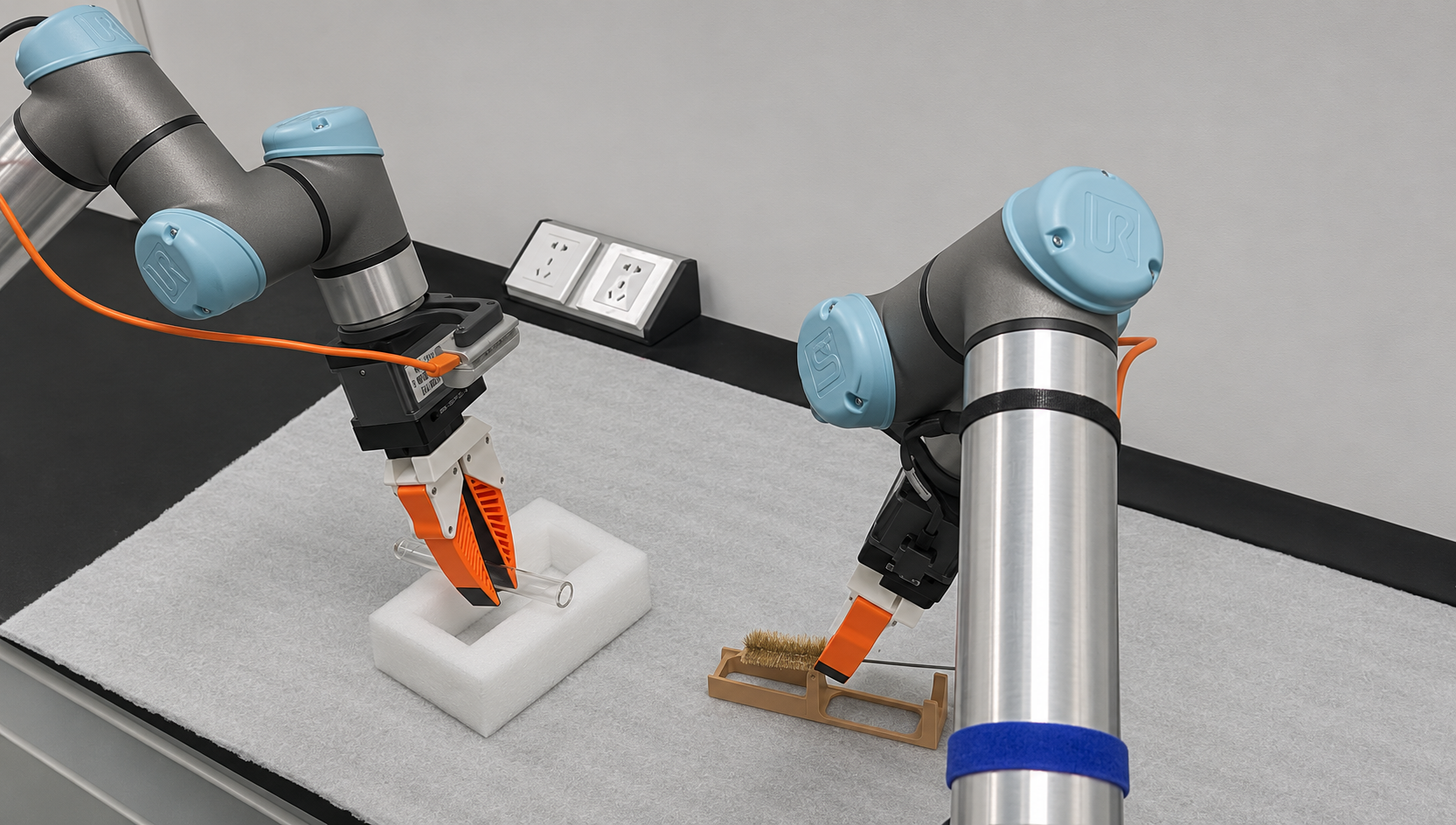}\\[-1pt]
		{\footnotesize (b) Tube Cleaning}
	\end{minipage}
	\caption{Real-robot dual-arm tasks: (a) Peg-in-hole assembly; (b) Tube Cleaning.}
	\label{fig:real-tasks}
\end{figure}
\begin{figure}[!t]
	\centering
	\includegraphics[width=1\columnwidth,height=\textheight,keepaspectratio]{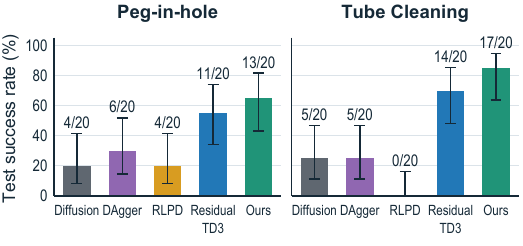}
	\caption{Real-robot 20-trial test success rates for five methods on
		Peg-in-hole (left) and Tube Cleaning (right). Annotations show successes
		out of 20 trials; error bars denote asymmetric 95\% Wilson confidence
		intervals.}\label{fig:real-results}
\end{figure}
\begin{figure*}[!t]
	\centering
	\includegraphics[width=0.86\textwidth]{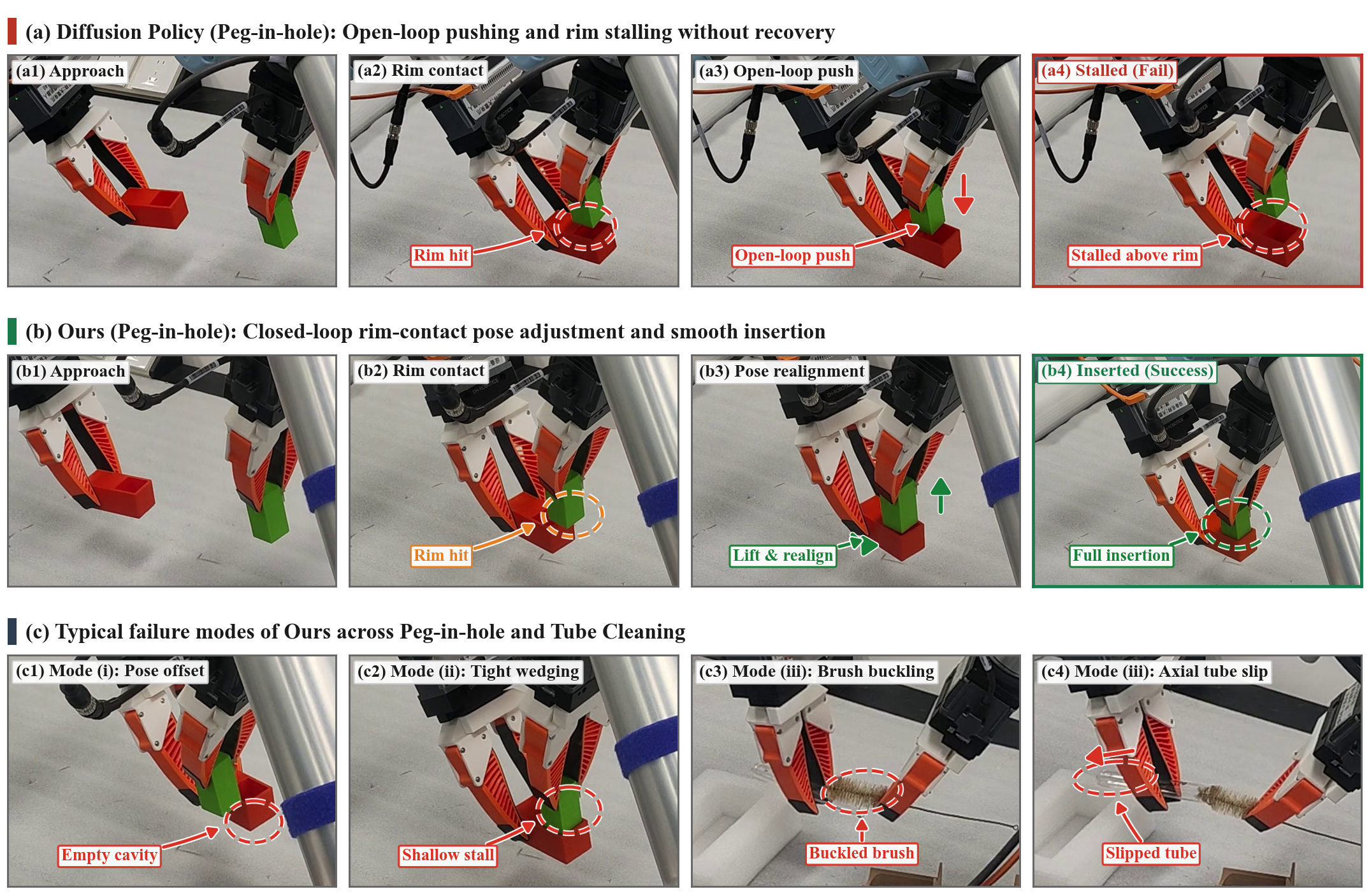}
	\caption{Real-robot closed-loop recovery vs. open-loop stalling and typical failure modes: (a)~frozen Diffusion Policy on Peg-in-hole stalls above the empty cavity after rim contact; (b)~our method relieves contact and cooperatively realigns poses for full-depth insertion; (c)~remaining failure modes of our method: (c1)~large pose offset, (c2)~tight-clearance shallow wedging until timeout, and (c3)--(c4)~off-axis rim contact causing brush buckling or axial tube slip.}
	\label{fig:real-recovery-failure}
\end{figure*}
\begin{figure}[!t]
	\centering
	\includegraphics[width=0.96\columnwidth]{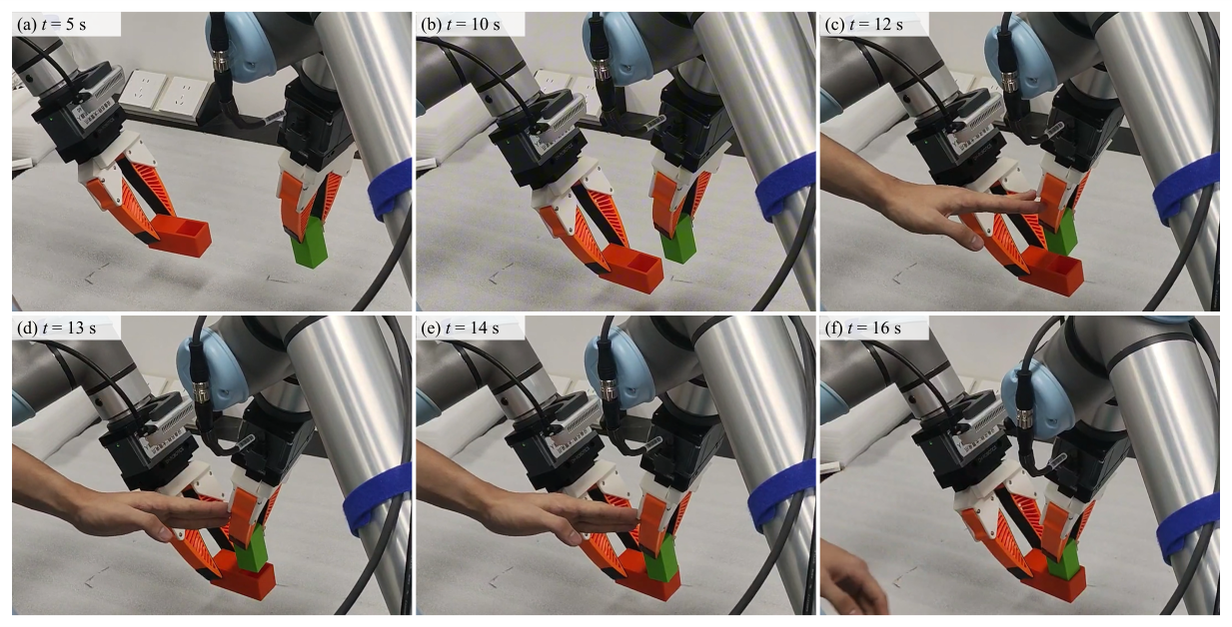}\\[-1pt]
	{\footnotesize (a) External physical disturbance on the end effector}\\[3pt]
	\includegraphics[width=0.96\columnwidth]{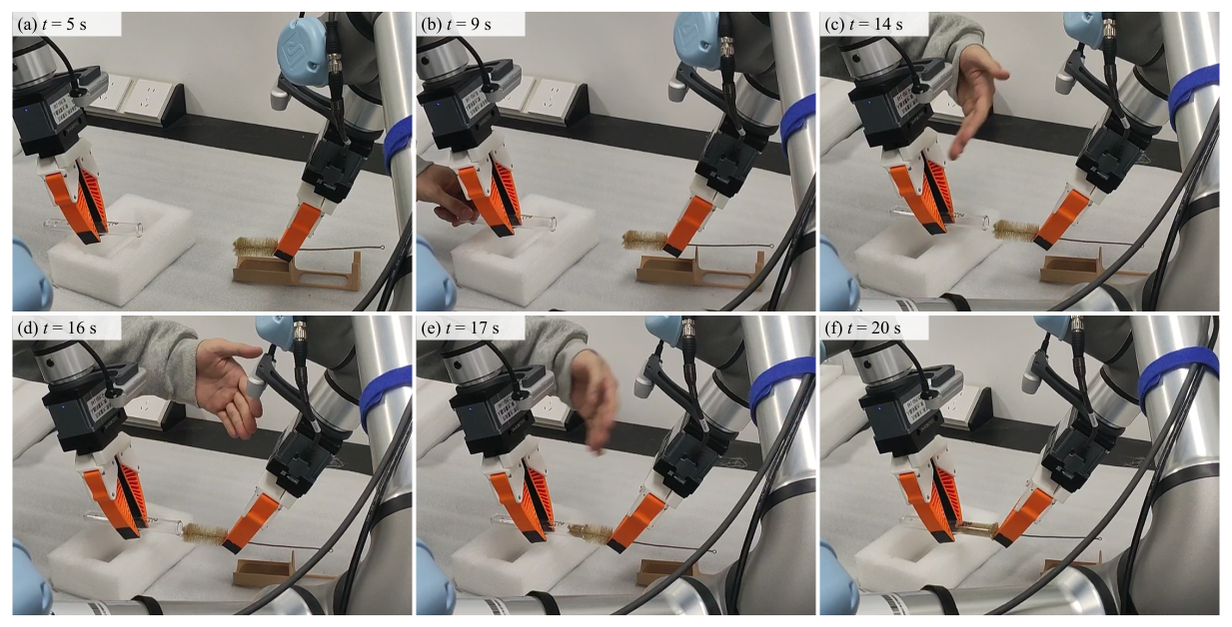}\\[-1pt]
	{\footnotesize (b) Transient external camera perturbation}
	\caption{Snapshots of real-robot dual-arm closed-loop recovery under external disturbances: (a) pose recovery and task completion under external physical disturbance on the end effector; (b) continuous execution and closed-loop correction under transient external camera perturbation.}
	\label{fig:robustness}
\end{figure}
\subsubsection{Quantitative Results and Baseline
Analysis}\label{quantitative-results-and-baseline-analysis}

Fig.~\ref{fig:real-tasks} displays the two physical tasks on the
dual-UR7e platform, and Fig. \ref{fig:real-results} reports 20-trial
test success counts, success rates, and asymmetric 95\% Wilson
confidence intervals across all five methods.

As shown in Fig.~\ref{fig:real-results}, our method achieves completion rates
of 65.0\% on Peg-in-hole and 85.0\% on Tube Cleaning, exhibiting steady
progressive gains from offline imitation to ordinary residual learning
and the full framework. Among external baselines, frozen Diffusion
Policy suffers from camera calibration offsets, grasp slippage, and
open-loop action chunking, preventing autonomous recovery once
millimeter-scale deviations arise during tight alignment or sustained
contact. Without a frozen prior, RLPD frequently triggers workspace or
torque safety limits under the 100k-step budget and fails completely on
long-horizon Tube Cleaning (0.0\%), highlighting the necessity of frozen
motion priors for safe real-robot exploration. DAgger remains limited by
discrete expert-correction coverage and retraining lag under continuous
contact disturbances.

Relative to these external baselines, Residual TD3 elevates success
rates to 55.0\% and 70.0\%, and our method adds a further 10.0 and 15.0
percentage points. Notably, comparing simulated and physical Two-arm
Peg-in-hole reveals highly consistent gains across both platforms, while
the higher physical baseline benefits from passive finger compliance and
low-level 125 Hz admittance control absorbing minor lateral contact
impulses.

\subsubsection{Closed-Loop Recovery Behavior and Typical Failure
Modes}\label{closed-loop-recovery-behavior-and-typical-failure-modes}

Fig.~\ref{fig:real-recovery-failure} visually contrasts physical execution
dynamics across policies and summarizes the remaining failure modes,
confirming that the primary advantage of our method lies in online
closed-loop error recovery during contact. In Peg-in-hole, whenever
slight angular tilt or rim contact occurs near the socket entrance
(Fig.~\ref{fig:real-recovery-failure}(a2)), frozen Diffusion Policy
continues pushing open-loop along its queued action chunk
(Fig.~\ref{fig:real-recovery-failure}(a3)), deflecting the compliant
fingers and stalling above the empty cavity until timeout
(Fig.~\ref{fig:real-recovery-failure}(a4)). Under comparable initial rim
contact (Fig.~\ref{fig:real-recovery-failure}(b2)), our method instead
outputs per-time-step residual corrections from fresh visual and
proprioceptive observations, slightly relieving contact while
cooperatively leveling the socket and straightening the peg
(Fig.~\ref{fig:real-recovery-failure}(b3)) before smoothly completing
full-depth insertion via low-level admittance compliance
(Fig.~\ref{fig:real-recovery-failure}(b4)). In Tube Cleaning, our method
similarly refines entry alignment at the tube mouth and maintains stable
coaxial dual-arm support along the glass inner wall throughout the
cleaning stroke, whereas open-loop Diffusion Policy frequently stalls or
buckles the brush against the tube rim under minor misalignment.

Across the remaining failed trials of our method (7/20 in Peg-in-hole and
3/20 in Tube Cleaning), three representative failure modes dominate
(Fig.~\ref{fig:real-recovery-failure}(c)): (i) large initial or approach
relative-pose offsets exceeding the cumulative adjustment capacity of
bounded residual clipping within the episode horizon, causing the peg or
brush to miss the target entrance entirely (e.g., sliding past the outer
socket wall with the cavity visibly empty in
Fig.~\ref{fig:real-recovery-failure}(c1)); (ii) severe tight-clearance
wedging during Peg-in-hole insertion where visual and proprioceptive
observations alone cannot directly resolve exact contact-force and
torque-coupling directions, leading to shallow stalling and repeated
micro-probing until timeout (Fig.~\ref{fig:real-recovery-failure}(c2));
and (iii) off-axis rim contact during Tube Cleaning entry that elevates
localized contact resistance---either buckling the flexible brush outside
the tube (Fig.~\ref{fig:real-recovery-failure}(c3)) or inducing axial
object slip through the compliant gripper jaws
(Fig.~\ref{fig:real-recovery-failure}(c4))---and under excessive contact
loads may trigger low-level torque or workspace safety termination.

\subsubsection{Qualitative Robustness Validation Under External
Disturbances}\label{qualitative-robustness-validation-under-external-disturbances}

To further examine closed-loop resilience under unexpected physical and
perceptual perturbations, qualitative robustness tests were conducted on
the dual-UR7e platform under two representative disturbance regimes:
external physical pushes on the end effector and transient
occlusion/perturbation of the external camera. Because disturbance
timing and amplitude are applied manually and randomly during execution,
representative keyframe recovery snapshots are presented qualitatively
in Fig. \ref{fig:robustness}.

As illustrated in Fig. \ref{fig:robustness}(a), when a sudden external
push perturbs the end effector during cooperative approach and fine
alignment, the low-level admittance controller immediately buffers
impact forces and suppresses closed-chain internal-force spikes to
prevent hardware overload or object drop; subsequently, the residual
policy generates targeted per-step corrections from updated multiview
images and 26-dimensional proprioception, rapidly eliminating
relative-pose drift without disrupting the frozen base policy's
long-horizon task intent. As illustrated in Fig.
\ref{fig:robustness}(b), during brief external-camera occlusion or view
perturbation, the diffusion policy's action chunking maintains
short-horizon motion continuity while multiview visual inputs fused with
joint, end-effector pose, and gripper states prevent control divergence;
once clean visual feedback resumes, per-step residual control promptly
compensates for minor accumulated pose errors to complete the task.
Together, these tests confirm that uniting long-horizon action priors,
high-frequency residual feedback, and low-level admittance compliance
yields practical online disturbance recovery on real hardware.

\subsection{Discussion}\label{discussion}

Synthesizing simulation comparisons, progressive ablations, and
mechanism statistics confirms that performance gains stem from the
orthogonal synergy between PBC state-adaptive regularization and
Soft-Stage PER across distinct task geometries. As verified in Fig.
\ref{fig:pbc-statistics}, PBC preserves substantial within-batch state
differentiation and directs larger residual adjustments to
low-probability, high-entropy contact states---supplying the primary
cumulative gains on Threading, Box Cleanup, and Peg-in-hole while
protecting reliable nominal priors on Lift. Complementarily, Soft-Stage
PER adapts to task structure: it breaks late-stage precision bottlenecks
on continuous-alignment Threading (doubling the evaluation success rate
in Table \ref{tab:ablation}) and enriches late-stage \(\text{gate}=1\)
transitions on discrete-multistage Box Cleanup (Fig.
\ref{fig:replay-statistics}) to simultaneously maximize NAUC and
compress successful execution length (Fig. \ref{fig:episode-length}).

Real-robot evaluations and external-disturbance tests further
substantiate the framework's engineering practicality (Figs.
\ref{fig:real-results}--\ref{fig:robustness}). Because PBC and
Soft-Stage PER operate strictly during training, deployed forward
inference matches ordinary residual TD3 and reliably meets the 15 Hz
high-level policy loop alongside 125 Hz low-level admittance servoing on
real hardware, improving both contact-rich success rates and disturbance
resilience.

Viewed through the typical real-robot failure modes
(Fig.~\ref{fig:real-recovery-failure}(c)) and small-clearance
simulation assembly, operating boundaries reflect a coupled trade-off
among residual action scale, frozen PBC state coverage, and high-level
visual observability: bounded residuals safeguard hardware exploration
while capping single-step recovery under very large initial offsets;
frozen PBC trained offline on base-policy rollouts encounters
confidence-extrapolation limits under extreme wedging configurations;
and vision plus proprioception alone cannot directly sense fine internal
wrench couplings during tight blind contact.

\section{Conclusion}\label{sec:conclusion}

To address distribution shift and closed-chain contact deviations in
offline imitation policies for dual-arm manipulation, this article
proposes a residual reinforcement learning framework combining a frozen
pretrained diffusion base policy, per-step residual TD3 correction, PBC
state-adaptive residual regularization, and Soft-Stage PER. Freezing the
base policy preserves long-horizon coordination priors while PBC adapts
residual L2 penalties to observation-dependent base-policy reliability,
and Soft-Stage PER modulates TD error with dual-arm stage gating and
normalized QP constraint diagnostics to prioritize scarce contact and
recovery transitions with zero deployment-time inference overhead.

Comparative evaluations, progressive ablations, mechanism analyses, and
physical disturbance tests across four simulated benchmarks and two
real-robot dual-arm tasks demonstrate consistent improvements in task
success rate, cumulative learning stability, and multistage execution
efficiency over frozen imitation, interactive imitation, and
representative reinforcement learning baselines, validating the
complementary roles of PBC and Soft-Stage PER. Future work will explore
incremental calibrations of PBC using online interaction data together
with force/tactile multimodal sensing (e.g., visuo-tactile policy
pretraining~\cite{r29}) and adaptive residual bounds to
further strengthen robustness under extreme tolerances and large
disturbances.

\FloatBarrier

\end{document}